\documentclass[letterpaper]{article} 
\usepackage{aaai2027}  
\usepackage[hyphens]{url}  
\usepackage{graphicx} 
\usepackage{natbib}  
\usepackage{caption} 
\usepackage{amsmath}
\usepackage{amssymb}
\usepackage{xcolor}
\usepackage{algorithm}
\usepackage{algorithmic}

\usepackage{newfloat}
\usepackage{listings}
\DeclareCaptionStyle{ruled}{labelfont=normalfont,labelsep=colon,strut=off} 
\floatstyle{ruled}
\newfloat{listing}{tb}{lst}{}
\floatname{listing}{Listing}

\usepackage{booktabs}
\usepackage{multirow}
\usepackage{colortbl}
\newcommand{\bts}{\textbf{\textcolor{violet}{BTS}}}
\usepackage{placeins}
\usepackage{array}

\title{Beyond Teacher Scores: VLM-based External Verification for Sparsely Annotated Oriented Object Detection}
\author{
    Chanyeong Park\textsuperscript{\rm 1}\thanks{Work done while at Chung-Ang University.},
    Dongyoung Kim\textsuperscript{\rm 1},
    Hyunsun Park\textsuperscript{\rm 1}\corresponding,
    Joonki Paik\textsuperscript{\rm 2,3}\corresponding
}
\affiliations{
    \textsuperscript{\rm 1}Meissa Inc., Republic of Korea\\
    \textsuperscript{\rm 2}Department of Metaverse Convergence, Chung-Ang University, Seoul 06974, Republic of Korea\\
    \textsuperscript{\rm 3}Department of Artificial Intelligence, Chung-Ang University, Seoul 06974, Republic of Korea\\
    cypark@meissa.ai, dykim@meissa.ai, paikj@cau.ac.kr, hspark@meissa.ai
}

\begin{document}

\maketitle

\begin{abstract}
Pseudo-labeling is essential for Sparsely Annotated Oriented Object Detection (SAOOD), but selecting reliable pseudo labels remains challenging. Many existing pipelines determine pseudo-label reliability primarily from confidence or consistency signals produced by the teacher detector. However, objects in remote-sensing imagery vary widely in scale and orientation, and their surrounding context is informative. Even high-confidence predictions can therefore contain incorrect orientations or misaligned boxes. We address this limitation by reformulating pseudo-label selection as an \emph{external semantic verification} problem rather than a detector-internal confidence estimation problem. Specifically, we propose a two-stage external verification framework. We first adapt CLIP into a detector-external verifier using sparse annotations and then integrate it into a teacher-student pipeline for pseudo-label selection. To support oriented object detection, we further introduce a geometry-aware representation that renders the oriented bounding box and angle direction on a context-aware crop. Based on this representation, the verifier jointly assesses class consistency, orientation correctness, and localization plausibility. By decoupling pseudo-label selection from detector confidence, the proposed method provides richer and more reliable pseudo supervision. Experiments show consistent gains across diverse annotation ratios. These results demonstrate the effectiveness of external semantic verification for robust learning in SAOOD.
\end{abstract}

\begin{figure}[!ht]
  \centering
  \hspace*{0.05\columnwidth}%
  \begin{minipage}[t]{0.42\columnwidth}
    \centering
    \includegraphics[width=\linewidth]{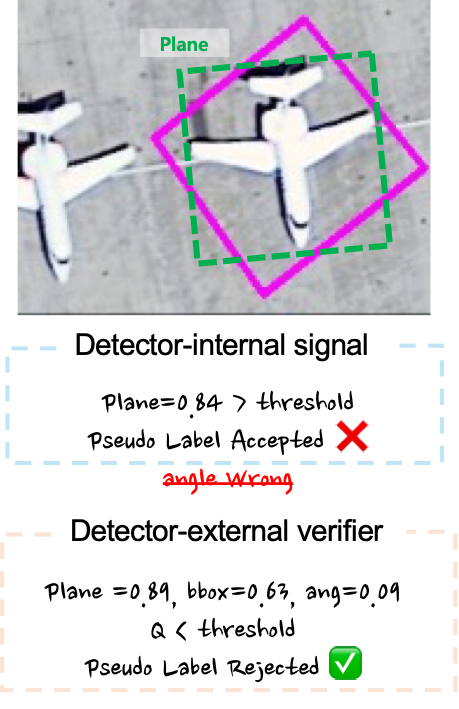}
  \end{minipage}\hspace{0.06\columnwidth}
  \begin{minipage}[t]{0.42\columnwidth}
    \centering
    \includegraphics[width=\linewidth]{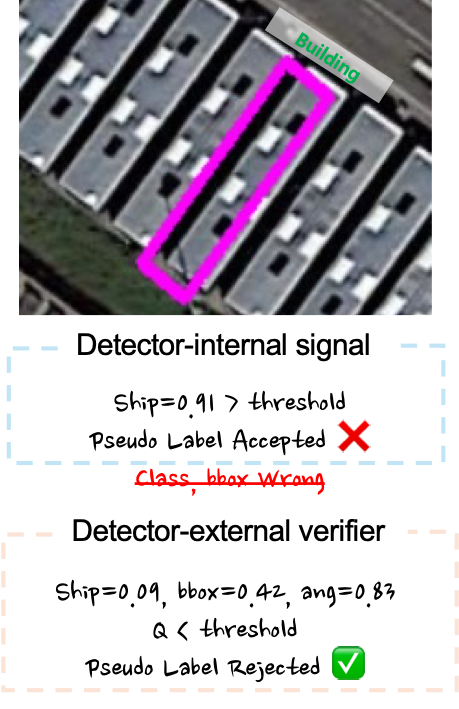}
  \end{minipage}
  \caption{Limitations of detector-internal filtering. High-confidence but geometrically wrong proposals pass internal thresholds yet are rejected by our external verifier.}
  \label{fig:firstpage_examples}
\end{figure}

\section{Introduction}

Oriented object detection is particularly important in remote-sensing imagery, where objects such as ships, aircraft, and vehicles appear at arbitrary orientations, are often densely distributed, and exhibit large variations in aspect ratio~\cite{xia2018dota}. Compared with horizontal bounding boxes, oriented bounding boxes provide tighter localization and explicitly represent object orientation~\cite{ding2019roi,han2020s2anet,xie2021oriented,han2021redet,xu2024boundary}. However, annotating oriented boxes requires tightly fitting each object and specifying its orientation, which is considerably more labor-intensive than annotating horizontal boxes, especially in aerial scenes containing many small, densely distributed objects.

To alleviate this burden, recent studies have investigated \emph{Sparsely Annotated Oriented Object Detection} (SAOOD) and \emph{Semi-supervised Oriented Object Detection} (SOOD)~\cite{zhou2023calibratedteacher,wang2023sood,lu2024pecl,wang2025mcl,li2025llmassisted,lin2026s2teacher,zhao2025denserteacher}. Related annotation-efficient settings further reduce supervision through point annotations, partial boxes, or combinations of sparse and partial annotations~\cite{yu2025point2rboxv2,liu2026pwood,zhang2026spwood}. Most pseudo-label-based approaches build on teacher--student self-training developed for semi-supervised object detection~\cite{sohn2020stac,liu2021unbiased,xu2021softteacher,zhou2022denseteacher,li2022pseco,shehzadi2025step}. Under sparse annotation, however, unlabeled foreground instances coexist with true background and may therefore be incorrectly suppressed. This issue is particularly severe for oriented detection, where a valid pseudo label must jointly specify the correct class, orientation, and spatial extent.

Existing SAOOD methods improve pseudo-label reliability through confidence calibration, progressive exploration, relational modeling, multi-view consistency, and semantic guidance~\cite{zhou2023calibratedteacher,wang2023sood,wu2024relational,lu2024pecl,wang2025mcl,li2025llmassisted,lin2026s2teacher}. However, proposal acceptance in these methods ultimately relies on confidence, consistency, or quality estimates produced within a detector trained from incomplete annotations. Even pixel-level spatial-consistency estimation remains coupled to the detector's own representations and prediction errors~\cite{zhu2026pqa}. These internal signals do not guarantee joint correctness: a high-scoring proposal may predict the correct class while having an incorrect orientation or a poorly aligned box (Fig.~\ref{fig:firstpage_examples}). Raising the confidence threshold may discard useful proposals, whereas lowering it may admit semantic and geometric errors.

\begin{figure}[!t]
  \centering
  \includegraphics[width=0.95\columnwidth]{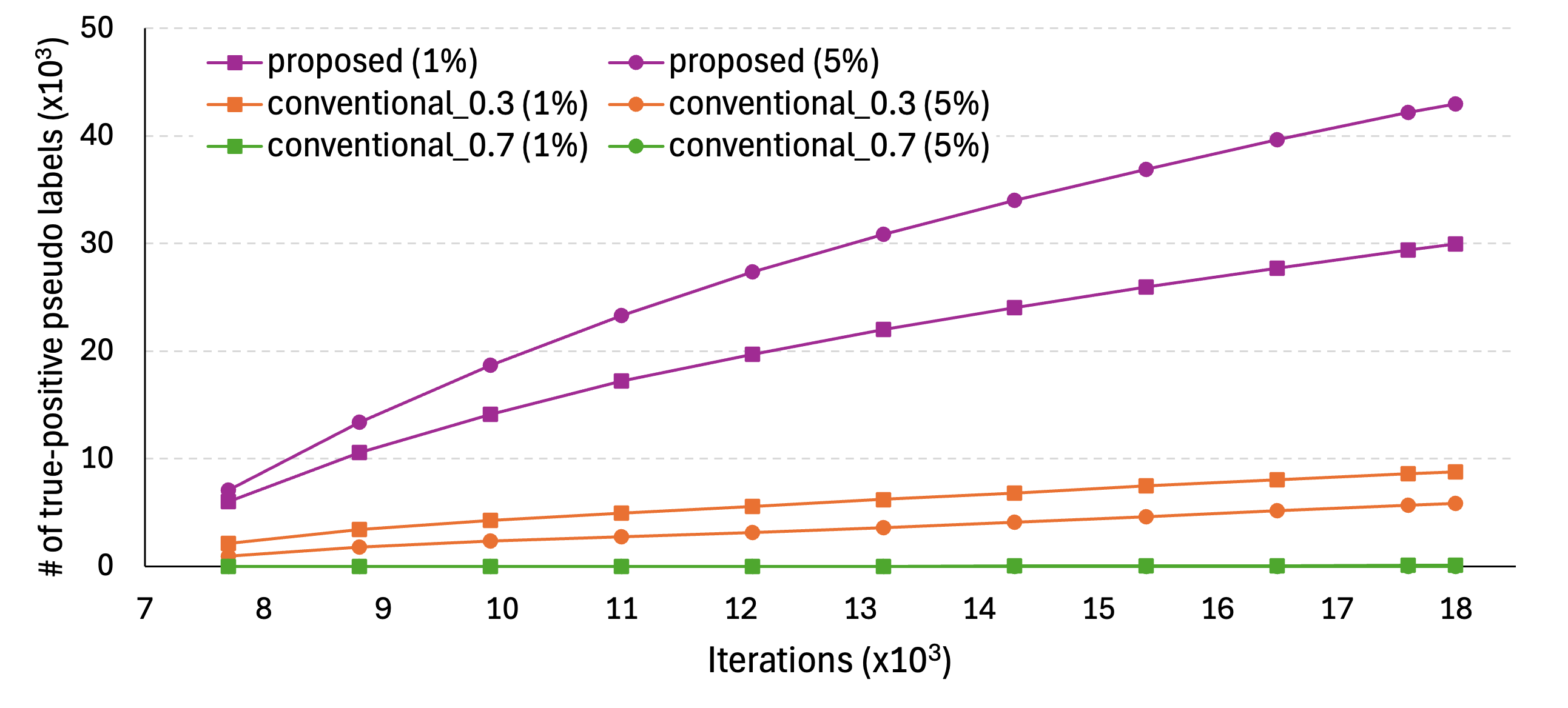}\\[2pt]
  \caption{Number of true-positive pseudo labels retained during training on DOTA-v1.0. Confidence-based filtering with $\tau \in \{0.3, 0.7\}$ retains relatively few true positives at both 1\% and 5\% annotation ratios. Our full method, which combines detector-external verification with the pseudo-label bank, retains substantially more true-positive pseudo labels throughout training. Ground truth is used only for this post-hoc analysis.}
  \label{fig:firstpage_curve}
\end{figure}

Vision--language models offer an external source of semantic evidence for addressing this limitation. CLIP provides transferable image--text representations~\cite{radford2021clip}. Prompt-learning methods such as CoOp, CoCoOp, VPT, MaPLe, and LoGoPrompt efficiently adapt its textual and visual representations to downstream tasks~\cite{zhou2022coop,zhou2022cocoop,jia2022vpt,khattak2023maple,shi2023logoprompt}. Recent detection methods have incorporated multimodal priors through CLIP-conditioned features, teacher-derived text queries, semantic guidance, and open-prompt remote-sensing detection~\cite{yao2025adaptfg,shehzadi2025step,li2025llmassisted,huang2025openrsd}. However, these methods do not formulate pseudo-label selection as detector-external proposal verification that jointly evaluates class consistency, orientation correctness, and localization quality.

We therefore reformulate pseudo-label selection as \emph{detector-external semantic and geometric verification}. The proposed framework, Beyond Teacher Scores (\bts{}), first adapts CLIP into a detector-external verifier using sparse annotations and then integrates the verifier into a teacher--student SAOOD pipeline. In Stage~1, CoOp and VPT adapt CLIP's textual and visual representations for three complementary verification tasks: class consistency, orientation correctness, and localization quality. Inspired by visual prompt engineering~\cite{shtedritski2023redcircle}, we encode each oriented proposal as a context-aware crop overlaid with its box contour and orientation arrow. This geometry-aware representation makes both the surrounding object context and the proposal geometry explicit to the verifier.

In Stage~2, the adapted verifier evaluates teacher proposals before they are used for student supervision. The three branch scores are fused to control pseudo-label acceptance and weighting, while a pseudo-label bank preserves verified proposals across training iterations. Together, these components reject high-confidence predictions with semantic or geometric errors and retain valid proposals that confidence thresholding would otherwise discard. As shown in Fig.~\ref{fig:firstpage_curve}, our full framework, which combines detector-external verification with the pseudo-label bank, retains substantially more true-positive pseudo labels than confidence-based filtering throughout training.

\textbf{Contributions.} Our main contributions are threefold:
\begin{itemize}
    \setlength{\itemsep}{1pt}
    \setlength{\parskip}{0pt}
    \setlength{\parsep}{0pt}
    \item \textbf{Detector-external formulation.} We formulate pseudo-label acceptance in SAOOD as detector-external multi-aspect verification, explicitly assessing class consistency, orientation correctness, and localization quality beyond teacher confidence.

    \item \textbf{Two-stage verification framework.} We develop a two-stage framework that adapts CLIP using sparse annotations and integrates its fused verification scores, together with a pseudo-label bank, into teacher--student learning for reliable pseudo supervision.

    \item \textbf{Geometry-aware multi-aspect verifier.} We design a context-aware proposal representation that explicitly renders box extent and orientation, and train complementary verification branches to assess class consistency, orientation correctness, and localization quality.

\end{itemize}

Extensive experiments on DOTA-v1.0, DOTA-v1.5, and HRSC2016 demonstrate consistent improvements across annotation ratios and teacher--student detector frameworks.

\begin{figure*}[!t]
  \centering
  \includegraphics[width=\textwidth]{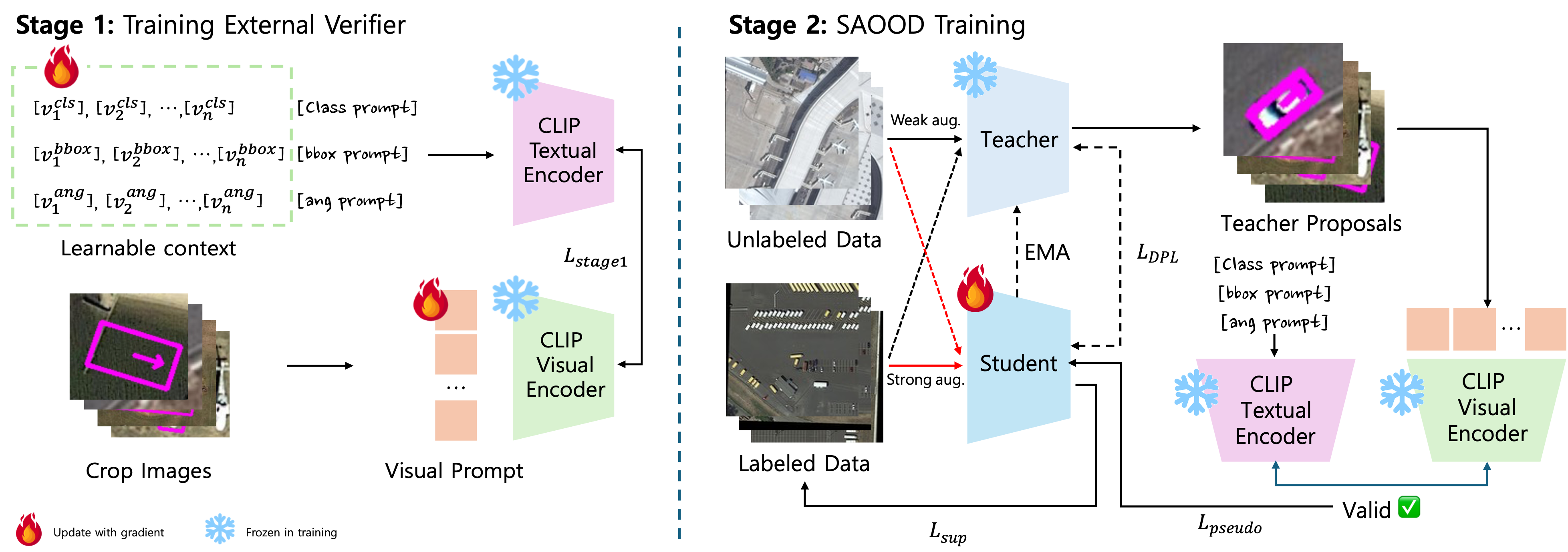}
  \caption{Overview of the proposed two-stage external verification framework for SAOOD. Stage 1 adapts CLIP as a geometry-aware verifier, and Stage 2 integrates the adapted verifier into teacher--student learning for reliable pseudo supervision. In Stage~2, \emph{Labeled Data} denotes patches that retain sparse instance annotations and may still contain unlabeled objects, unlike fully annotated images in semi-supervised detection.}
  \label{fig:proposed_verifier}
\end{figure*}

\section{Method}

\subsection{Overview}

As illustrated in Fig.~\ref{fig:proposed_verifier}, the proposed framework consists of two stages. Stage 1 adapts CLIP using sparse annotations to construct a geometry-aware, multi-aspect verifier. Stage 2 integrates the adapted verifier into a teacher--student SAOOD pipeline, where verified proposals supervise an additional pseudo-label branch alongside the original training objective.

Formally, let $\mathcal{D}=\{(x_i, y_i^s)\}_{i=1}^{N}$ denote the sparsely annotated training set of $N$ images, where $x_i$ is the $i$-th image and $y_i^s=\{(c_{im},b_{im})\}_{m=1}^{M_i^s}$ is its sparse set of $M_i^s$ labeled oriented instances. Each instance has a class label $c_{im}$ and an oriented box $b_{im}=(\xi_{im},\upsilon_{im},w_{im},h_{im},\theta_{im})$ with center $(\xi_{im},\upsilon_{im})$, width $w_{im}$, height $h_{im}$, and orientation angle $\theta_{im}$.

The goal is to train an oriented detector under sparse annotation by preserving a larger set of valid pseudo labels through external semantic verification.

\subsection{Stage 1: Training External Verifier}

Using the sparse annotations, Stage 1 constructs a task-specific training set and adapts pre-trained CLIP to evaluate three complementary aspects of each oriented proposal: class consistency, orientation correctness, and localization quality. Inspired by visual prompt engineering~\cite{shtedritski2023redcircle}, we overlay the oriented-box contour and orientation arrow on each context-aware crop, making both semantic context and proposal geometry explicit to the verifier. Importantly, the class branch is formulated as a multi-class recognition problem, whereas the angle and box branches are formulated as binary prediction problems.

\subsubsection{Geometry-aware Multi-aspect Training Set}

From the sparse labels, each annotated oriented instance is rendered into a context-aware crop $z_n$. Its oriented box and angle direction are drawn on the image. Let $\mathcal{A}=\{\mathrm{cls},\mathrm{ang},\mathrm{box}\}$ and $\mathcal{D}_v=\{(z_n,\{y_n^a\}_{a\in\mathcal{A}})\}_{n=1}^{N_v}$ denote the resulting verifier training set, where $N_v$ is the number of verifier training samples. The full crop construction, perturbation types, and label definitions are provided in the appendix (Sec.~B.1).

\subsubsection{Prompt-based Multi-aspect Verification}

Let $E_I(\cdot)$ and $E_T(\cdot)$ denote the CLIP image and text encoders. The input crop is embedded as $\mathbf{e}_n^{I}=E_I(z_n)$, and each branch $a\in\mathcal{A}$ uses a text prompt $\mathcal{T}_c^a$ with embedding $\mathbf{e}_c^a=E_T(\mathcal{T}_c^a)$. Each branch computes scaled cosine-similarity logits and applies a softmax over its branch-specific label set:
\begin{equation}
\begin{aligned}
g_{n,c}^{a}
&=\exp(\eta_a)\,
\mathrm{sim}\!\left(\mathbf{e}_n^I,\mathbf{e}_c^a\right),\\
p_n^{a}
&=\mathrm{softmax}\!\left(
\left[g_{n,c}^{a}\right]_{c\in\mathcal{C}_a}
\right).
\end{aligned}
\label{eq:verifier_posterior}
\end{equation}
Here, $\mathrm{sim}(\mathbf{u},\mathbf{v})=\mathbf{u}^{\top}\mathbf{v}/(\lVert\mathbf{u}\rVert_2\lVert\mathbf{v}\rVert_2)$, and $\eta_a$ is a learnable branch-specific logit scale. For $K$ foreground classes, the class branch uses $\mathcal{C}_{\mathrm{cls}}=\{1,\dots,K,K+1\}$, where $K+1$ denotes the background class. The angle and box branches use $\mathcal{C}_{\mathrm{ang}}=\mathcal{C}_{\mathrm{box}}=\{0,1\}$. For the angle and box branches, labels $0$ and $1$ indicate invalid and valid proposals, respectively. The final literal templates are summarized below. The P1--P6 prompt-group definitions are provided in Table~\ref{tab:clip_finetune_ablation}. Additional implementation details are given in the appendix (Sec.~B.1).

\par
{\setlength{\fboxsep}{3pt}
\noindent\fcolorbox{blue!65!black}{blue!4}{%
\begin{minipage}{0.965\linewidth}
\textcolor{blue!75!black}{\textbf{\large Class Prompt}}\hfill\textcolor{blue!55!black}{\textsf{Semantic Validity}}
\par\hrule\par
\textcolor{green!45!black}{\textbf{Positive}}: \texttt{"Aerial image crop. An object is inside the drawn box. class: $c_k$."}
\par
\textcolor{red!65!black}{\textbf{Negative}}: \texttt{"Aerial image crop. The drawn box contains only background with no object."}
\end{minipage}%
}
}
\par
\vspace{3pt}

\par
{\setlength{\fboxsep}{3pt}
\noindent\fcolorbox{orange!80!black}{orange!5}{%
\begin{minipage}{0.965\linewidth}
\textcolor{orange!80!black}{\textbf{\large Angle Prompt}}\hfill\textcolor{orange!65!black}{\textsf{Orientation Consistency}}
\par\hrule\par
\textcolor{green!45!black}{\textbf{Positive}}: \texttt{"Aerial image crop. The arrow direction correctly matches the object orientation."}
\par
\textcolor{red!65!black}{\textbf{Negative}}: \texttt{"Aerial image crop. The arrow direction does not match the object orientation."}
\end{minipage}%
}
}
\par
\vspace{3pt}

\par
{\setlength{\fboxsep}{3pt}
\noindent\fcolorbox{violet!80!black}{violet!5}{%
\begin{minipage}{0.965\linewidth}
\textcolor{violet!75!black}{\textbf{\large Box Prompt}}\hfill\textcolor{violet!60!black}{\textsf{Localization Quality}}
\par\hrule\par
\textcolor{green!45!black}{\textbf{Positive}}: \texttt{"Aerial image crop. The drawn box tightly and accurately encloses the object."}
\par
\textcolor{red!65!black}{\textbf{Negative}}: \texttt{"Aerial image crop. The drawn box does not tightly fit the object."}
\end{minipage}%
}
}
\par

\subsubsection{Complementary Prompt Adaptation for Multi-aspect Verification}

Although CLIP provides strong generic vision--language priors, its original representation is not directly optimized for verifying oriented proposals in aerial imagery. Therefore, Stage 1 adapts CLIP using CoOp~\cite{zhou2022coop} and VPT~\cite{jia2022vpt}, which play complementary roles. CoOp aligns the textual prompt space with class consistency, orientation correctness, and localization plausibility, while VPT adapts the visual representation to focus on rendered geometric cues such as box shape, direction arrows, and surrounding context. Together, CoOp and VPT make the verifier sensitive to both semantic content and rendered geometric cues, enabling complementary assessment of class, orientation, and localization.

\subsubsection{Stage 1 Objective}

For each training sample $z_n$, the verifier predicts
\begin{equation}
p_n^{\mathrm{cls}},\quad p_n^{\mathrm{ang}},\quad p_n^{\mathrm{box}},
\end{equation}
where $p_n^{\mathrm{cls}}$ is a $(K+1)$-way class posterior, and $p_n^{\mathrm{ang}}$ and $p_n^{\mathrm{box}}$ are 2-way posteriors for angle and box validity.

All three branches are trained with cross-entropy loss and can be written in a unified form:
\begin{equation}
\mathcal{L}_{a}
=
-\frac{1}{N_v}\sum_{n=1}^{N_v}\log p_n^{a}(y_n^{a}),
\quad a\in\mathcal{A}.
\end{equation}
Accordingly, the Stage-1 objective is
\begin{equation}
\mathcal{L}_{\mathrm{stage1}}=\mathcal{L}_{\mathrm{cls}}+\mathcal{L}_{\mathrm{ang}}+\mathcal{L}_{\mathrm{box}}.
\end{equation}

The verifier parameters $\psi$, including the CoOp contexts, VPT tokens, and branch-specific logit scales, are optimized as
\begin{equation}
\psi^*=\arg\min_{\psi}\mathcal{L}_{\mathrm{stage1}}.
\end{equation}
The pre-trained CLIP image and text encoders remain frozen throughout Stage 1.

\subsection{Stage 2: SAOOD Training}

Stage 2 integrates the adapted verifier into the Dense Teacher framework~\cite{zhou2022denseteacher}. Teacher-generated proposals are evaluated for class, orientation, and localization validity, and the fused verifier score controls both pseudo-label acceptance and loss weighting. The resulting pseudo labels supervise an additional branch while the original supervised and dense pseudo-label objectives are retained.

\subsubsection{Teacher-generated Oriented Proposals}

For each training image $x_i$, the teacher detector produces a proposal set
\begin{equation}
\mathcal{P}_i=\{d_{ij}\}_{j=1}^{M_i},
\qquad
d_{ij}=(\hat c_{ij},\hat b_{ij},s_{ij}).
\end{equation}
Here, $M_i$ is the number of teacher-generated proposals for image $x_i$, and $\hat c_{ij}$, $\hat b_{ij}$, and $s_{ij}$ denote the teacher-predicted class, oriented box, and confidence score of the $j$-th proposal, respectively. The teacher confidence $s_{ij}$ is used for proposal ranking before verification, whereas final acceptance is determined by the verifier score defined below. 
Although this proposal set provides broad candidate coverage, it also contains a substantial amount of noise under sparse annotation, particularly for small, elongated, or densely packed objects in aerial imagery. 
To alleviate this issue, Stage 2 introduces an explicit verifier-guided selection procedure prior to pseudo-label acceptance.

\subsubsection{Representative Proposal Verification}

To avoid exhaustive verification, class-wise rotated non-maximum suppression selects a representative subset of teacher proposals:
\begin{equation}
\label{eq:representatives}
\mathcal{R}_i=\mathrm{RNMS}(\mathcal{P}_i),
\qquad
\mathcal{R}_i \subseteq \mathcal{P}_i,
\end{equation}
where $\mathcal{R}_i$ denotes the representative proposals for image $x_i$. The RNMS parameters are provided in the appendix (Sec.~B.2). For each representative proposal $r_{ik}=(\hat c_{ik},\hat b_{ik},s_{ik})$, we construct a verifier input $z_{ik}=\operatorname{RenderCrop}(x_i,\hat b_{ik})$ by extracting a context-aware crop and overlaying its box contour and orientation arrow. Applying the adapted verifier to $z_{ik}$ produces $p_{ik}^{\mathrm{cls}}$, $p_{ik}^{\mathrm{ang}}$, and $p_{ik}^{\mathrm{box}}$.

For each representative proposal $r_{ik}\in\mathcal{R}_i$, the adapted verifier defines three aspect-wise positive scores:
\begin{equation}
\label{eq:aspect_scores}
\begin{aligned}
v_{ik}^{\mathrm{cls}}&=p_{ik}^{\mathrm{cls}}(\hat c_{ik}), &
v_{ik}^{\mathrm{ang}}&=p_{ik}^{\mathrm{ang}}(1),\\
v_{ik}^{\mathrm{box}}&=p_{ik}^{\mathrm{box}}(1).&&
\end{aligned}
\end{equation}
The class branch therefore scores the teacher-predicted class rather than replacing it with the verifier's own argmax prediction. These scores are combined using multiplicative fusion:
\begin{equation}
\label{eq:quality_fusion}
q_{ik}
=
\left(v_{ik}^{\mathrm{cls}}\right)^{\gamma_{\mathrm{cls}}}
\left(v_{ik}^{\mathrm{ang}}\right)^{\gamma_{\mathrm{ang}}}
\left(v_{ik}^{\mathrm{box}}\right)^{\gamma_{\mathrm{box}}},
\end{equation}
where $\gamma_{\mathrm{cls}},\gamma_{\mathrm{ang}},\gamma_{\mathrm{box}}>0$ denote fusion exponents. The multiplicative form requires support from all three aspects, so a low semantic or geometric score directly suppresses the final quality score.

\subsubsection{Verifier-guided Pseudo-label Acceptance and Bank}

At training iteration $t$, the newly accepted representative set is defined as
\begin{equation}
\label{eq:accepted_set}
\mathcal{S}_i^{(t)}
=
\{(\hat c_{ik},\hat b_{ik},q_{ik}) \mid r_{ik}\in\mathcal{R}_i,\ q_{ik}\ge\delta\}.
\end{equation}
Here, $(\hat c_{ik},\hat b_{ik})$ are the pseudo class label and oriented box inherited from representative proposal $r_{ik}$. A representative proposal is accepted when its verifier score reaches the threshold $\delta$.

To preserve reliable proposals across training iterations, the accepted labels are merged into a per-image pseudo-label bank:
\begin{equation}
\label{eq:pseudo_bank}
\mathcal{B}_i^{(t)}
=
\mathrm{Merge}\!\left(\mathcal{B}_i^{(t-1)},\mathcal{S}_i^{(t)}\right).
\end{equation}
The bank stores the class, oriented box, and verifier score of each accepted entry. When entries of the same class overlap, the proposal with the higher verifier score is retained. Additional rules for merging, retention, deduplication, and capacity control are detailed in the appendix (Sec.~B.2).

The verifier-based rule can retain proposals with modest teacher confidence when their class, orientation, and localization scores are sufficiently high. The bank preserves these verified proposals across iterations, even when they are absent from later teacher outputs.

\subsubsection{Student Training with Dense Teacher and Pseudo-supervised Branch}

The student detector $f_{\phi_{\mathrm{stu}}}$ is optimized with the original Dense Teacher objective and an additional pseudo-supervised branch built from verifier-accepted bank entries. Let
$\mathcal{B}_i^{(t)}=\{(\tilde c_{im},\tilde b_{im},\tilde q_{im})\}_{m=1}^{\widetilde M_i^{(t)}}$
denote the pseudo-label bank for image $x_i$ at iteration $t$, where $\widetilde M_i^{(t)}$ is the number of stored bank entries. Here, $\tilde c_{im}$, $\tilde b_{im}$, and $\tilde q_{im}$ are the pseudo class label, oriented box, and verifier score of the $m$-th bank entry, respectively.

Apart from using verifier-accepted bank entries as targets, the pseudo-supervised branch follows the same target-assignment procedure and classification and regression losses as the supervised branch. Each pseudo-label contribution is additionally weighted by its verifier score. For a non-empty bank, the image-level pseudo-supervised loss is defined as
\begin{equation}
\label{eq:pseudo_loss}
\begin{aligned}
\mathcal{L}_{\mathrm{pseudo}}^{(i,t)}
&=
\frac{1}{\widetilde M_i^{(t)}}
\sum_{m=1}^{\widetilde M_i^{(t)}}
\tilde q_{im}
\Big[
\ell_{\mathrm{cls}}
(f_{\phi_{\mathrm{stu}}}(x_i),\tilde c_{im})
\\[-2pt]
&\qquad\qquad\qquad
+
\ell_{\mathrm{reg}}
(f_{\phi_{\mathrm{stu}}}(x_i),\tilde b_{im})
\Big].
\end{aligned}
\end{equation}
Here, $\ell_{\mathrm{cls}}$ and $\ell_{\mathrm{reg}}$ denote the classification and regression losses, respectively, and $\tilde q_{im}$ serves as an unnormalized sample-wise weight within the image-level average. This weighting allows higher-quality pseudo labels to contribute more strongly. When $\widetilde M_i^{(t)}=0$, we set $\mathcal{L}_{\mathrm{pseudo}}^{(i,t)}=0$. The pseudo-supervised loss $\mathcal{L}_{\mathrm{pseudo}}$ is obtained by averaging the image-level losses over the mini-batch.

The complete time-dependent objective is
\begin{equation}
\label{eq:overall_objective}
\mathcal{L}(t)
=
\mathcal{L}_{\mathrm{sup}}
+
\lambda_{\mathrm{DPL}}(t)\mathcal{L}_{\mathrm{DPL}}
+
\lambda_{\mathrm{pseudo}}(t)\mathcal{L}_{\mathrm{pseudo}}.
\end{equation}
Here, $\mathcal{L}_{\mathrm{sup}}$ denotes the sparse supervised loss, and $\mathcal{L}_{\mathrm{DPL}}$ denotes the original Dense Teacher dense pseudo-label (DPL) loss. The sparse ground-truth annotations are used only by $\mathcal{L}_{\mathrm{sup}}$. They are not merged into the pseudo-label bank. $\mathcal{L}_{\mathrm{DPL}}$ supervises dense per-location teacher predictions, whereas $\mathcal{L}_{\mathrm{pseudo}}$ supervises the box-level bank entries accepted by the verifier. The activation and ramp-up schedules for $\lambda_{\mathrm{DPL}}(t)$ and $\lambda_{\mathrm{pseudo}}(t)$ are provided in the appendix (Sec.~B.2).

Teacher parameters are updated by exponential moving average:
\begin{equation}
\phi_{\mathrm{tea}}
\leftarrow
\mu\phi_{\mathrm{tea}}
+
(1-\mu)\phi_{\mathrm{stu}},
\end{equation}
where $\phi_{\mathrm{tea}}$ and $\phi_{\mathrm{stu}}$ denote the teacher and student parameters, respectively, and $\mu\in[0,1)$ is the EMA momentum coefficient.

\section{Experimental Results}

\subsection{Experimental Setup}

We implement our framework on top of RSST, MMDetection and MMRotate~\cite{li2025llmassisted, chen2019mmdetection,zhou2022mmrotate}. The primary configuration augments Dense Teacher~\cite{zhou2022denseteacher} with a Rotated FCOS detector~\cite{tian2019fcos}. To test detector and framework generality, we also integrate the same verifier into Unbiased Teacher~\cite{liu2021unbiased} with Oriented R-CNN~\cite{xie2021oriented}. The verifier is adapted from CLIP ViT-L/14 using CoOp and VPT while keeping the CLIP encoders frozen.

We evaluate on DOTA-v1.0~\cite{xia2018dota} and DOTA-v1.5~\cite{ding2022dota} for aerial scenes and HRSC2016~\cite{liu2017hrsc2016} for ship detection. Following the standard SAOOD protocol, we retain 1/2/5/10\% of the instances for DOTA-v1.0. We retain 10/20/30\% for DOTA-v1.5 and HRSC2016. Sparse splits are sampled per image and category before patch cropping; the sampling protocol and results on additional sparse splits are given in the appendix (Secs.~B.3 and~E.4). All compared methods, including Unbiased Teacher~\cite{liu2021unbiased}, Dense Teacher~\cite{zhou2022denseteacher}, RSST~\cite{li2025llmassisted}, and S$^2$Teacher~\cite{lin2026s2teacher}, are re-trained in the same codebase using their official code and configurations, so that every entry shares identical sparse splits and an identical evaluation setup. The two semi-supervised methods are re-trained under the sparse-annotation setting rather than their original setting, in which a fraction of the images is fully annotated; their values therefore differ from those reported in their original papers. We report mAP$_{50}$ on DOTA. On HRSC2016, we report both mAP$_{50}$ and mAP$_{50:95}$. Unless otherwise noted, $\delta=0.3$ and $(\gamma_{\mathrm{cls}},\gamma_{\mathrm{ang}},\gamma_{\mathrm{box}})=(1.2,0.7,0.8)$ are fixed across all datasets, annotation ratios, and detector frameworks.

Additional implementation, training, and verifier-construction details are provided in the appendix (Secs.~B.1--B.2).

\begin{table}[t]
\centering
\caption{mAP$_{50}$ on DOTA-v1.0 under different annotation ratios.
The best results are in \textbf{bold} and the second best are \underline{underlined}.}
\label{tab:ratio_comparison}
\footnotesize
\renewcommand{\arraystretch}{1.05}
\setlength{\tabcolsep}{5pt}
\resizebox{\columnwidth}{!}{%
\begin{tabular}{lcccc}
\toprule
\textbf{Method} & \textbf{1\%} & \textbf{2\%} & \textbf{5\%} & \textbf{10\%} \\
\midrule
\multicolumn{5}{@{}l}{\textit{Semi-supervised (sparse setting)}}\\
Unbiased Teacher~\cite{liu2021unbiased}              & 50.12 & 52.96 & 56.78 & 60.58 \\
Dense Teacher~\cite{zhou2022denseteacher}            & 51.09 & 53.81 & 60.12 & 61.93 \\
\midrule
\multicolumn{5}{@{}l}{\textit{Sparsely annotated}}\\
RSST~\cite{li2025llmassisted}                        & 54.10 & \underline{58.87} & \underline{63.26} & 65.24 \\
S$^2$Teacher~\cite{lin2026s2teacher}                 & \underline{55.29} & 56.81 & 59.87 & 62.03 \\
\rowcolor{violet!10}\bts{} (Unbiased Teacher)                  & 51.23 & 54.85 & 59.40 & \underline{67.10} \\
\rowcolor{violet!10}\bts{} (Dense Teacher)                      & \textbf{55.77} & \textbf{59.02} & \textbf{63.77} & \textbf{68.44} \\
\bottomrule
\end{tabular}
}
\end{table}

\begin{table}[t]
\centering
\caption{DOTA-v1.5 mAP$_{50}$ at 10/20/30\%.}
\label{tab:v15}
\footnotesize
\renewcommand{\arraystretch}{1.2}
\setlength{\tabcolsep}{8pt}
\begin{tabular}{lccc}
\toprule
\textbf{Method} & \textbf{10\%} & \textbf{20\%} & \textbf{30\%} \\
\midrule
RSST~\cite{li2025llmassisted} & 55.10 & \underline{59.77} & 62.33 \\
S$^2$Teacher~\cite{lin2026s2teacher} & \underline{57.74} & 59.11 & \underline{63.02} \\
\rowcolor{violet!10}\textbf{\bts{} (Dense Teacher)} & \textbf{62.35} & \textbf{63.89} & \textbf{64.47} \\
\bottomrule
\end{tabular}
\end{table}

\begin{table}[!t]
\centering
\caption{HRSC2016 mAP$_{50}$/mAP$_{50:95}$ at 10/20/30\%.}
\label{tab:hrsc}
\footnotesize
\renewcommand{\arraystretch}{1.2}
\setlength{\tabcolsep}{4pt}
\begin{tabular}{lccc}
\toprule
\textbf{Method} & \textbf{10\%} & \textbf{20\%} & \textbf{30\%} \\
\midrule
RSST~\cite{li2025llmassisted} & \underline{62.2/34.2} & \underline{83.8/52.2} & 86.0/56.8 \\
S$^2$Teacher~\cite{lin2026s2teacher} & 60.8/33.9 & 83.2/51.9 & \underline{86.1/57.1} \\
\rowcolor{violet!10}\textbf{\bts{} (Dense Teacher)} & \textbf{68.7/36.3} & \textbf{85.2/53.6} & \textbf{86.5/59.0} \\
\bottomrule
\end{tabular}
\end{table}

\subsection{Main Results}

\setcounter{topnumber}{3}
\setcounter{totalnumber}{4}

\begin{figure*}[t]
  \centering
  \begin{minipage}[t]{0.73\textwidth}
    \vspace{0pt}
    \centering
    \begin{minipage}[t]{0.31\linewidth}
      \centering
      \includegraphics[width=\linewidth]{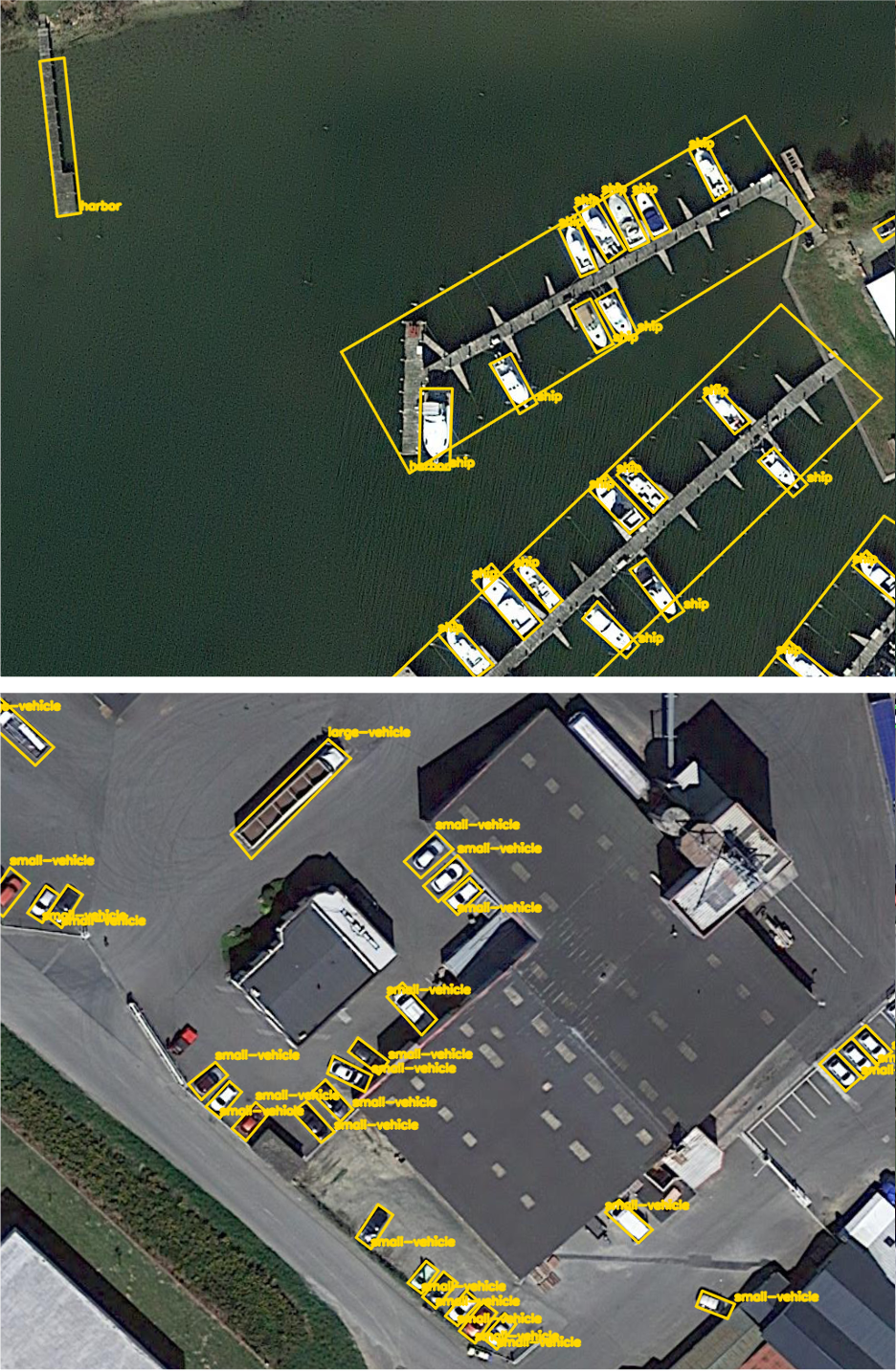}
      \\[2pt]{\footnotesize (a) GT}
    \end{minipage}\hfill
    \begin{minipage}[t]{0.31\linewidth}
      \centering
      \includegraphics[width=\linewidth]{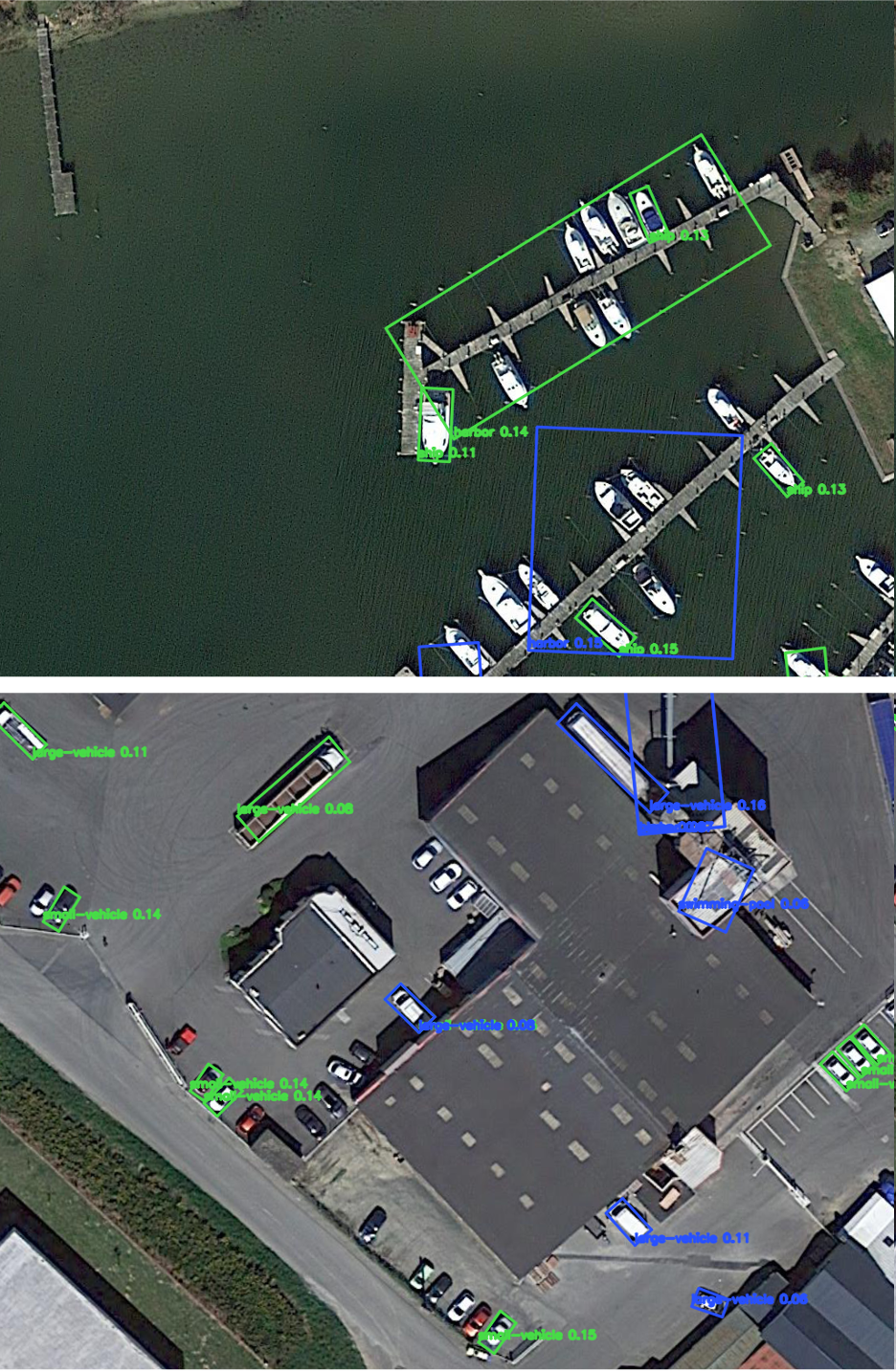}
      \\[2pt]{\footnotesize (b) RSST}
    \end{minipage}\hfill
    \begin{minipage}[t]{0.31\linewidth}
      \centering
      \includegraphics[width=\linewidth]{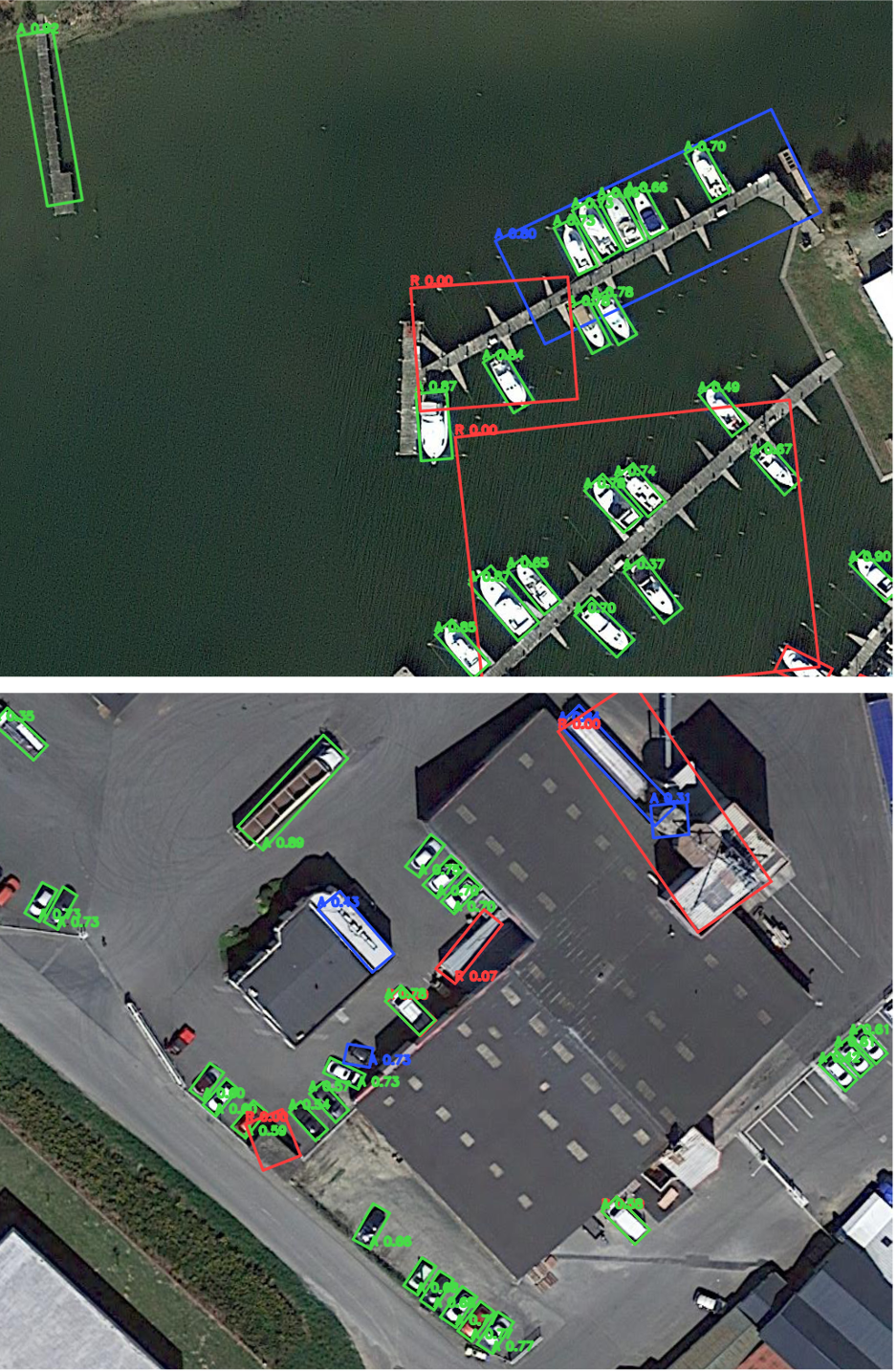}
      \\[2pt]{\footnotesize (c) \bts{}}
    \end{minipage}
    \captionof{figure}{Qualitative comparison of pseudo-label quality. (a) GT, (b) RSST, and (c) \bts{}. \textcolor{yellow!70!black}{Yellow} denotes GT, \textcolor{green!50!black}{green} denotes samples overlapping with GT, \textcolor{blue}{blue} denotes non-overlapping samples, and \textcolor{red}{red} denotes samples rejected by the verifier. The bottom row is a dense scene of small vehicles; size- and density-wise results are given in the appendix (Sec.~E.5).}
    \label{fig:quali}
  \end{minipage}\hfill
  \begin{minipage}[t]{0.24\textwidth}
    \vspace{0pt}
    \centering
    \includegraphics[width=0.65\linewidth]{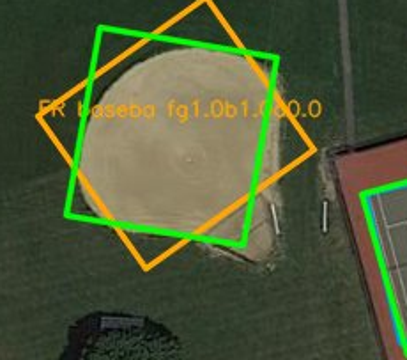}
    \\[2pt]{\footnotesize (a) False reject}

    \vspace{2pt}
    \includegraphics[width=0.65\linewidth]{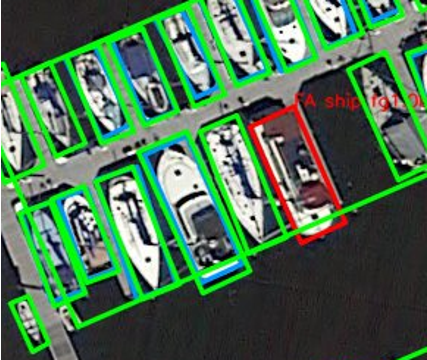}
    \\[2pt]{\footnotesize (b) False accept}
    \captionof{figure}{Failure modes. (a) \textcolor{orange!80!black}{Orange} indicates a false reject on a near-symmetric object. (b) \textcolor{red}{Red} indicates a false accept in a crowded scene, and \textcolor{green!50!black}{green} indicates GT.}
    \label{fig:failure}
  \end{minipage}
\end{figure*}

\paragraph{Performance across datasets, annotation regimes, and detector frameworks (Tables~\ref{tab:ratio_comparison}--\ref{tab:hrsc}).}
\bts{} (Dense Teacher) achieves the best performance across all datasets and annotation ratios. As shown in Table~\ref{tab:ratio_comparison}, our Dense Teacher-based model outperforms both S$^2$Teacher and RSST at every DOTA-v1.0 annotation ratio. Across DOTA-v1.0 and DOTA-v1.5, the gain varies with both candidate availability and the amount of direct supervision, rather than changing monotonically with the annotation ratio. As shown in Table~\ref{tab:v15}, the margin on DOTA-v1.5 decreases from 4.61 points at 10\% to 4.12 and 1.45 points at 20\% and 30\%, respectively. One possible explanation is that, under extreme sparsity, performance is constrained by whether missing objects enter the candidate pool. As the candidate pool becomes richer, the verifier has more opportunities to convert teacher proposals into reliable pseudo supervision. Its relative contribution narrows as direct supervision becomes abundant. When integrated with Dense Teacher and Unbiased Teacher at 10\% annotations, \bts{} achieves 68.44 and 67.10 mAP$_{50}$, improving the baselines by 6.51 and 6.52 points. The verifier improves both baselines at every other ratio as well, by 4.68/5.21/3.65 points over Dense Teacher and 1.11/1.89/2.62 points over Unbiased Teacher at 1/2/5\%. These results demonstrate consistent benefits in both one-stage and two-stage teacher--student frameworks. HRSC2016 provides additional evidence under a stricter localization metric (Table~\ref{tab:hrsc}). At 10\%, \bts{} improves RSST from 62.2/34.2 to 68.7/36.3 mAP$_{50}$/mAP$_{50:95}$. At 30\%, it retains a 1.9-point advantage in mAP$_{50:95}$ despite only a 0.4-point mAP$_{50}$ margin. Thus, \bts{} remains useful under stricter oriented-localization evaluation even when the gain in mAP$_{50}$ becomes small. The verifier is used only during training, so inference cost is identical to the baseline, whereas Stage-2 training requires about $3.5\times$ wall-clock time and $1.4\times$ GPU memory relative to Dense Teacher at 10\% annotations (Sec.~C). Including Stage-1 adaptation, the total cost is 99.9 versus 24 GPU-hours. On four independently sampled sparse splits, the mean gain over RSST on DOTA-v1.0 is 1.04/1.41/0.74/2.52 points at 1/2/5/10\%, with \bts{} ahead on every split except one at 5\% (Sec.~E.4). Per-class results are provided in the appendix (Sec.~E.2).

\begin{table}[t]
\centering
\begin{minipage}[t]{0.48\columnwidth}
\centering
\captionof{table}{Sensitivity to verifier threshold $\delta$ on DOTA-v1.0 with 10\% annotations.}
\label{tab:clip_q_sensitivity}
\small
\renewcommand{\arraystretch}{1.12}
\setlength{\tabcolsep}{6pt}
\begin{tabular}{lc}
\toprule
\textbf{$\delta$} & \textbf{mAP$_{50}$ (\%)} \\
\midrule
\rowcolor{violet!10}0.3 & \textbf{68.44} \\
0.5 & 68.31 \\
0.7 & 63.33 \\
\bottomrule
\end{tabular}
\end{minipage}\hfill
\begin{minipage}[t]{0.48\columnwidth}
\centering
\captionof{table}{Pseudo-supervised loss weighting on DOTA-v1.0 with 1\% annotations.}
\label{tab:loss_weight_ablation}
\small
\renewcommand{\arraystretch}{1.12}
\setlength{\tabcolsep}{2pt}
\begin{tabular}{lc}
\toprule
\textbf{Setting} & \textbf{mAP$_{50}$ (\%)} \\
\midrule
\rowcolor{violet!10}$\tilde q_{im}$ only & \textbf{55.77} \\
$0.5\,\tilde s_{im} + 0.5\,\tilde q_{im}$ & 55.23 \\
\bottomrule
\end{tabular}
\end{minipage}
\end{table}

\subsection{Analysis of Method Design}

\begin{table}[t]
\centering
\caption{Verifier baselines and adaptation ablation under different angle/box prompt formulations at 1\% setting. Per-branch validation accuracy (\%) is measured on a held-out verifier-validation subset drawn from the sparsely annotated training set. No test data are used for prompt or hyperparameter selection.}
\label{tab:clip_finetune_ablation}
\small
\renewcommand{\arraystretch}{1.12}
\setlength{\tabcolsep}{2pt}
\begin{tabular*}{\columnwidth}{@{\extracolsep{\fill}}llcccc@{}}
\toprule
\textbf{Tuning} & \textbf{\shortstack{Prompt\\Setting}} & \textbf{cls} & \textbf{ang} & \textbf{box} & \textbf{avg} \\
\midrule
\shortstack[l]{Zero-shot CLIP\\\cite{radford2021clip}} & -- & 38.8 & 42.2 & 41.7 & 40.9 \\
\midrule
CoOp & P1+P5 & 84.8 & 31.2 & 61.6 & 59.2 \\
CoOp & P2+P5 & 84.9 & 42.8 & 61.8 & 63.2 \\
CoOp & P3+P5 & 84.7 & 57.2 & 61.3 & 67.7 \\
CoOp & P4+P5 & 84.4 & 71.5 & 61.4 & 72.4 \\
CoOp + VPT & P3+P5 & 96.4 & 90.7 & 77.6 & 88.2 \\
CoOp + VPT & P3+P6 & 96.5 & 87.4 & 86.4 & 90.1 \\
CoOp + VPT & P4+P5 & 97.0 & 87.9 & 78.7 & 87.9 \\
CoOp + VPT & P4+P6 & 97.0 & 87.5 & 88.3 & 90.9 \\
\bottomrule
\end{tabular*}
\par\vspace{3pt}
{\scriptsize\raggedright
\noindent\textbf{Prompt settings:}\\
\textbf{P1 (ang=18):} Numeric angle bins at 10$^\circ$ intervals from 0$^\circ$ to 170$^\circ$.\\
\textbf{P2 (ang=8):} Eight uniformly spaced orientation bins over $[0^\circ,180^\circ)$, defined using explicit angular intervals.\\
\textbf{P3 (ang=4):} Four uniformly spaced orientation bins over $[0^\circ,180^\circ)$, defined using explicit angular intervals.\\
\textbf{P4 (ang=2):} Binary orientation validity: matched vs. mismatched.\\
\textbf{P5 (box=4):} No match, loose, slightly misaligned, and tight.\\
\textbf{P6 (box=2):} Binary box validity: tight vs. not tight.
\par
}
\end{table}

\paragraph{External verification enables more reliable pseudo-label selection (Figs.~\ref{fig:quali} and~\ref{fig:firstpage_curve}, and Tables~\ref{tab:clip_q_sensitivity},~\ref{tab:loss_weight_ablation}, and~\ref{tab:selector_ablation}).}
Qualitatively, \bts{} retains proposals aligned with GT while rejecting semantic and geometric errors (Fig.~\ref{fig:quali}). The valid pseudo-label curve in Fig.~\ref{fig:firstpage_curve} also shows that the pseudo-label bank continues accumulating valid supervision rather than saturating early. The verifier-threshold ablation is consistent with this behavior (Table~\ref{tab:clip_q_sensitivity}): at 10\% annotations, $\delta=0.3$ and $\delta=0.5$ perform similarly (68.44 vs.\ 68.31), whereas $\delta=0.7$ loses 5.11 mAP$_{50}$. This result suggests that the higher threshold may remove useful supervision after many clear errors have already been rejected. Tuning the detector-internal threshold is not a comparable substitute: at 1\% annotations, teacher-confidence selection yields 53.46--54.47 mAP$_{50}$ across thresholds of 0.3, 0.5, and 0.7, compared with 55.77 for \bts{} (Sec.~D.2). Removing the pseudo-label bank reduces this to 55.44, indicating that verification and bank maintenance contribute jointly. At threshold 0.3, the margin of \bts{} over confidence selection grows from 1.30 points at 1\% to 4.20/3.46/5.83 points at 2/5/10\% (Table~\ref{tab:selector_ablation}). The weighting ablation isolates the same signal (Table~\ref{tab:loss_weight_ablation}): replacing the sample-wise weight $\tilde q_{im}$ in Eq.~\ref{eq:pseudo_loss} by $0.5\,\tilde s_{im}+0.5\,\tilde q_{im}$, where $\tilde s_{im}$ is the teacher confidence of the corresponding bank entry, lowers performance from 55.77 to 55.23. Detector confidence is therefore useful for candidate generation, whereas external validity provides the complementary acceptance and weighting signal. An ImageNet-pretrained ResNet-50 verifier trained on the same rendered crops is weaker than the adapted CLIP verifier on real teacher proposals (76.4 vs.\ 82.2 TP/FP AUC; Sec.~D.5). Fusion-weight and rendering-marker sensitivity analyses are provided in the appendix (Sec.~D.3).

\begin{figure}[!t]
\centering
\includegraphics[width=\columnwidth]{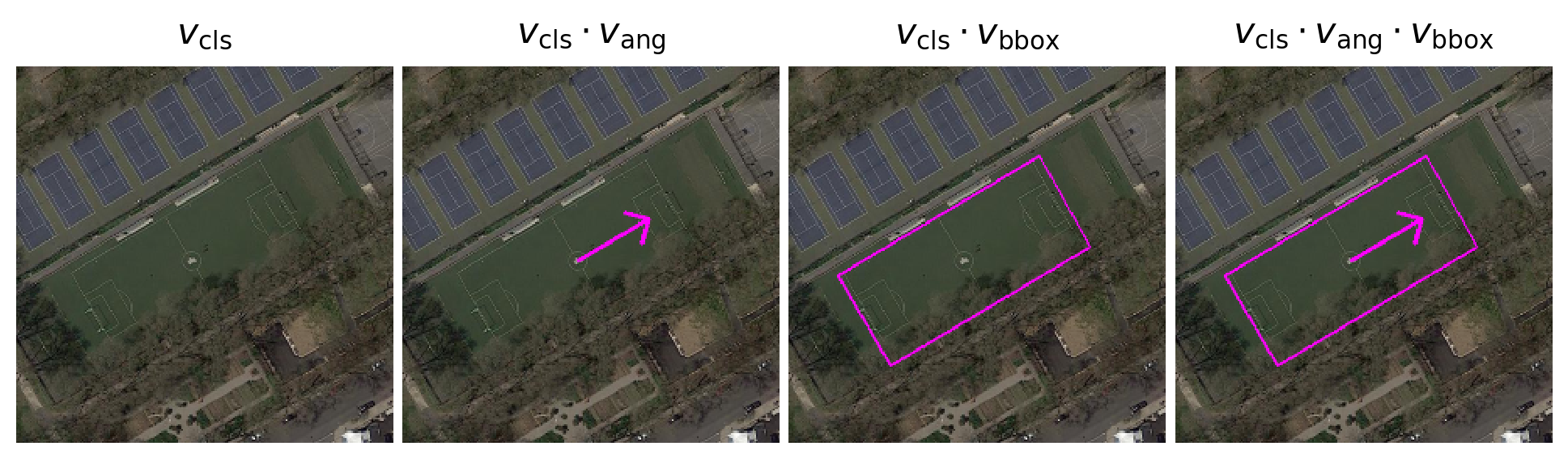}
\caption{From left to right: class-only, class+orientation, class+box, and full class+orientation+box verification for the same proposal.}
\label{fig:soccer}
\par\vspace{6pt}
\captionof{table}{Component ablation on DOTA-v1.0 with 10\% annotations.}
\label{tab:clip_component_ablation_10}
\footnotesize
\renewcommand{\arraystretch}{1.12}
\setlength{\tabcolsep}{4pt}
\begin{tabular}{lcccc}
\toprule
\textbf{Configuration} & \textbf{cls} & \textbf{ang} & \textbf{box} & \textbf{mAP$_{50}$ (\%)} \\
\midrule
Dense Teacher &  &  &  & 61.93 \\
\quad + verifier & \checkmark &  &  & 63.39 \\
\quad + verifier &  & \checkmark &  & 62.93 \\
\quad + verifier &  &  & \checkmark & 63.49 \\
\quad + verifier & \checkmark & \checkmark &  & 63.15 \\
\quad + verifier & \checkmark &  & \checkmark & 68.29 \\
\rowcolor{violet!10}\quad + verifier & \checkmark & \checkmark & \checkmark & \textbf{68.44} \\
\bottomrule
\end{tabular}
\end{figure}

\begin{figure}[!t]
\centering
\captionof{table}{Teacher-confidence selection (threshold 0.3) versus \bts{} on DOTA-v1.0 (mAP$_{50}$, \%), with the bank and training objective fixed.}
\label{tab:selector_ablation}
\small
\renewcommand{\arraystretch}{1.12}
\setlength{\tabcolsep}{5pt}
\begin{tabular}{lcc>{\columncolor{violet!10}}cc}
\toprule
\textbf{Ratio} & \textbf{Dense Teacher} & \textbf{Confidence} & \textbf{\bts{}} & \textbf{$\Delta$} \\
\midrule
1\% & 51.09 & 54.47 & \textbf{55.77} & $+1.30$ \\
2\% & 53.81 & 54.82 & \textbf{59.02} & $+4.20$ \\
5\% & 60.12 & 60.31 & \textbf{63.77} & $+3.46$ \\
10\% & 61.93 & 62.61 & \textbf{68.44} & $+5.83$ \\
\bottomrule
\end{tabular}
\end{figure}

\paragraph{Visual adaptation and complementary verification branches (Tables~\ref{tab:clip_finetune_ablation} and~\ref{tab:clip_component_ablation_10}, and Fig.~\ref{fig:soccer}).}
The verifier's competence is not inherited directly from zero-shot CLIP, whose three-branch average is only 40.9\% (Table~\ref{tab:clip_finetune_ablation}). Under the same P3+P5 prompts, adding VPT to CoOp raises the average from 67.7\% to 88.2\%. This increase includes a 33.5-point improvement in angle accuracy and shows that visual adaptation is necessary to interpret the rendered contour and direction cues. We use the binary P4+P6 formulation because it achieves the highest overall average (90.9\%) and directly matches the deployed validity decision. The end-to-end ablation then shows complementary branch roles (Table~\ref{tab:clip_component_ablation_10}). Class and box improve the 61.93 baseline by 1.46 and 1.56 points individually. Angle improves it by 1.00 point. Class+box accounts for 6.36 of the final 6.51-point gain. Adding the angle branch to class+box increases mAP$_{50}$ from 68.29 to 68.44 under the current split. This net gain is selective: AP$_{50}$ rises for classes such as baseball diamond ($+3.1$) and helicopter ($+1.6$) but falls for near-symmetric ones such as roundabout ($-2.2$) and storage tank ($-1.1$) (Sec.~D.1). Figure~\ref{fig:soccer} suggests that the direction cue becomes less reliable without spatial grounding from the box contour. Consistent with this observation, class+angle does not improve upon class alone in Table~\ref{tab:clip_component_ablation_10}, although this comparison does not by itself establish causality. The full model is therefore best viewed as a semantic--localization filter augmented by orientation verification. Additional branch-wise examples are provided in the appendix (Sec.~D.2).

\subsection{Failure Analysis}

Fig.~\ref{fig:failure} summarizes two remaining failure modes. First, approximately rotationally symmetric objects may not have a visually well-defined orientation. This ambiguity can cause the angle branch and multiplicative fusion to reject an otherwise valid proposal. Second, dense clusters of small objects yield limited target regions and ambiguous local context, occasionally causing class confusion or false acceptance. These failure cases indicate that explicit geometric verification is most reliable when the rendered orientation and target boundary are visually identifiable. Additional branch-score examples, computational analysis, and cross-dataset prompt-coverage limitations are provided in the appendix (Secs.~D.2, C, and D.4), respectively.

\section{Conclusion}

This paper reformulated pseudo-label selection for sparsely annotated oriented object detection as detector-external semantic and geometric verification. The proposed two-stage framework first adapts CLIP using sparse annotations and geometry-aware renderings, and then integrates the resulting verifier into teacher--student learning through pseudo-label selection, bank maintenance, and verifier-based loss weighting. The verifier jointly evaluates class consistency, orientation correctness, and localization plausibility without relying solely on detector confidence. Experiments on DOTA-v1.0, DOTA-v1.5, and HRSC2016 demonstrate consistent detection gains across multiple annotation ratios and detector architectures, while qualitative results indicate more reliable pseudo-label selection. Failure analysis further identifies limitations for approximately rotationally symmetric objects and crowded scenes containing small objects. Overall, these findings support detector-external vision--language priors as a useful complement to detector-internal candidate generation for learning oriented object detectors with sparse annotations.

\newpage
\section{Acknowledgments}
This work was supported by the Institute of Information \& Communications Technology Planning \& Evaluation (IITP) grant funded by the Korea government (MSIT) [RS-2021-II211341, Artificial Intelligence Graduate School Program (Chung-Ang University)] and by the National Research Foundation of Korea (NRF) grant funded by the Korea government (MSIT) (NRF-RS2024-00343863).

\bibliography{references_aaai2027_verified}

\clearpage
\setcounter{secnumdepth}{2}
\setcounter{section}{0}
\renewcommand{\thesection}{\Alph{section}.}
\renewcommand{\thesubsection}{\Alph{section}.\arabic{subsection}}

\section*{Appendix}

\noindent This appendix provides an extended related work discussion (Sec.~A) that complements the concise positioning in the Introduction. It then presents implementation details (Sec.~B), computational cost (Sec.~C), additional ablations and mechanistic analyses (Sec.~D), and cross-ratio, per-class, strict-IoU, split-stability, and size- and density-wise result analyses (Sec.~E).

\section{Related Work}\label{supp:related_work}

\subsection{Oriented Object Detection}\label{supp:related_ood}

Modern object detectors are commonly organized into two-stage, one-stage, and transformer-based architectures. Faster R-CNN, FCOS, DETR, Deformable DETR, DINO, and RT-DETR are representative examples~\cite{ren2015faster,tian2019fcos,carion2020detr,zhu2021deformable,zhang2023dino,zhao2024rtdetr}. Oriented object detection extends these formulations by replacing axis-aligned boxes with rotated boxes that more tightly enclose densely packed and arbitrarily oriented targets. Rotation-based region proposals were introduced for arbitrarily oriented scene text~\cite{ma2018arbitrary}. DOTA established the large-scale evaluation setting for aerial imagery~\cite{xia2018dota}. Several architectural directions emerged within this setting. RoI Transformer introduced rotated region transformation~\cite{ding2019roi}. Oriented R-CNN contributed an efficient oriented proposal generator~\cite{xie2021oriented}. ReDet exploited rotation-equivariant feature learning~\cite{han2021redet}. S$^2$ANet introduced deep feature alignment~\cite{han2020s2anet}. A further line of work targets the rotated-box parameterization itself. Angle periodicity makes the regression target discontinuous at the boundary of the angle range~\cite{xu2024boundary}. These advances substantially improve fully supervised localization. Their standard setting nevertheless assumes complete instance annotation. Under sparse labels, the detector faces the additional burden of distinguishing true background from unlabeled foreground while estimating orientation and object extent from incomplete supervision.

\subsection{Sparse and Semi-Supervised Oriented Object Detection}\label{supp:related_saood}

Semi-supervised object detection commonly follows teacher--student self-training. STAC established the recipe of pseudo-labeling combined with strong augmentation, using an offline teacher~\cite{sohn2020stac}. Unbiased Teacher and Soft Teacher then made the teacher an online exponential moving average of the student~\cite{liu2021unbiased,xu2021softteacher}. Dense Teacher replaced post-processed pseudo boxes with dense pseudo labels~\cite{zhou2022denseteacher}. PseCo improved consistency training and pseudo-label assignment~\cite{li2022pseco}. STEP-DETR introduced teacher-derived text queries into semi-supervised detection~\cite{shehzadi2025step}.

Oriented and remote-sensing variants improve pseudo-label reliability along distinct axes. Calibrated Teacher recalibrates detector confidence for sparsely annotated detection~\cite{zhou2023calibratedteacher}. SOOD supervises oriented pseudo labels with a rotation-aware adaptive weighting loss and a global consistency loss~\cite{wang2023sood}. Relational matching models inter-object relations under weak supervision~\cite{wu2024relational}. PECL couples progressive exploration of unlabeled regions with conformal learning~\cite{lu2024pecl}. MCL enforces multi-clue consistency between general and oriented predictions~\cite{wang2025mcl}. \citet{li2025llmassisted} distill LLM-derived semantic priors into class-aware dense pseudo-label assignment. S$^2$Teacher progressively mines pseudo labels for unlabeled objects from easy to hard instances~\cite{lin2026s2teacher}. It discards orientation-error pseudo labels through an angle-consistency mechanism over clustered teacher proposals. It also stabilizes reliable pseudo labels by temporally freezing high-confidence entries. These last two mechanisms are the nearest precedents for the orientation check and the pseudo-label bank used in this work. Both of them derive their evidence from the teacher's own proposals and confidence. Our verifier is instead trained separately and never observes the detector's features or scores. Complementary annotation-efficient formulations study point supervision, partial weak boxes, and mixtures of sparse and partial labels. Point2RBox-v2, PWOOD, and SPWOOD are recent examples~\cite{yu2025point2rboxv2,liu2026pwood,zhang2026spwood}.

These methods address different sources of undersupervision, including unreliable confidence, insufficient candidate coverage, weak geometric supervision, and limited category semantics. Despite these differences, many of these pipelines retain detector-coupled acceptance criteria based on confidence, agreement, or quality signals derived from a detector trained with incomplete annotations. Section~\ref{supp:related_verification} further discusses the implications of this coupling.

\subsection{Vision--Language Adaptation and Visual Prompting}\label{supp:related_vlm}

CLIP learns transferable image--text representations through large-scale contrastive pre-training~\cite{radford2021clip}. Prompt-learning methods adapt this prior with a small number of trainable parameters. CoOp learns task-specific textual contexts~\cite{zhou2022coop}. CoCoOp conditions the prompt on each input~\cite{zhou2022cocoop}. VPT inserts learnable visual tokens into the image encoder~\cite{jia2022vpt}. MaPLe couples prompt learning across the visual and textual branches, whereas LoGoPrompt uses synthetic text images as visual prompts~\cite{khattak2023maple,shi2023logoprompt}. These methods motivate our use of CoOp context vectors and VPT visual tokens to adapt the verifier while keeping both CLIP encoders frozen.

Recent detection methods employ multimodal priors in several distinct roles. AdaptFG maps CLIP class semantics into detector features under sparse annotations~\cite{yao2025adaptfg}. STEP-DETR constructs teacher-derived text queries~\cite{shehzadi2025step}. RSST supplies language-assisted semantic guidance for sparsely annotated remote-sensing detection~\cite{li2025llmassisted}. OpenRSD supports multimodal open prompts for remote-sensing object detection~\cite{huang2025openrsd}. These methods primarily incorporate multimodal priors within the detection pipeline for feature construction, query formation, label assignment, or label-space expansion. Section~\ref{supp:related_verification} discusses how the placement and role of the multimodal prior differ in our framework.

Visual prompting provides an additional design precedent. \citet{shtedritski2023redcircle} showed that drawing a red circle around an object can direct CLIP toward the indicated region while retaining global image context. That work does not study oriented boxes or direction arrows. Inspired by its region-indication principle, we introduce a geometry-aware visual query. The query renders an oriented-box contour and an angle-direction arrow on a context-aware crop. This rendering exposes the extent and the orientation of the proposal to the verifier.

\subsection{Detector-Internal Quality Estimation and External Verification}\label{supp:related_verification}

Confidence calibration~\cite{zhou2023calibratedteacher} and teacher--student agreement~\cite{liu2021unbiased,xu2021softteacher} can make detector-internal scores more informative. Localization-quality estimation adds an explicit geometric component. Recent pixel-level quality assessment shows how far this direction can be taken. It estimates spatial consistency for oriented-box ranking and alleviates the limitations of box-level IoU regression targets~\cite{zhu2026pqa}. These signals nevertheless remain coupled to detector representations or predictions learned under incomplete annotations. A detector can therefore assign a strong acceptance signal to a proposal that looks plausible but carries the wrong class, orientation, or spatial extent. Sparse labels provide little corrective supervision for precisely those cases.

Our verifier introduces a detector-external and architecturally separate source of proposal evidence. Each teacher prediction is re-rendered as an explicit image-space query and evaluated by a separately adapted CLIP model. The class branch tests category consistency, the angle branch tests orientation validity, and the box branch tests whether the rendered extent is plausible and tight. CoOp aligns the language-side decision boundaries for these judgments, while VPT introduces learnable visual tokens that help the frozen image encoder interpret the overlaid geometry.

Crucially, candidate generation and candidate validation are explicitly separated. The detector remains solely responsible for producing oriented proposals. The verifier neither generates nor refines these proposals; instead, it independently assesses already generated candidates and determines which of them are sufficiently reliable to supervise the student. The multimodal prior is therefore placed downstream of the detector as an external reliability check. This division of labor directly targets semantic and geometric errors that detector confidence alone may not reveal.

\section{Implementation Details}
\label{supp:impl}

\begin{table*}[!t]
\centering
\caption{Literal prompt templates for the groups evaluated in Table~6. The shared preamble \texttt{"Aerial image crop."} is omitted. Groups P2 and P3 use uniformly spaced intervals over $[0^\circ,180^\circ)$ under the angle convention of Sec.~\ref{supp:stage1_impl}. Rows marked $(\star)$ are used by the final verifier.}
\label{tab:prompt_all_groups}
\scriptsize
\renewcommand{\arraystretch}{1.05}
\setlength{\tabcolsep}{4pt}
\begin{tabular}{llp{0.60\textwidth}}
\toprule
\textbf{Group} & \textbf{Label set} & \textbf{Literal template (after the shared preamble)} \\
\midrule
Class $(\star)$ & $c_k$ ($k=1,\dots,K$) & \texttt{"An object is inside the drawn box. class: \{c\_k\}."} \\
(shared) & background ($K{+}1$) & \texttt{"The drawn box contains only background with no object."} \\
\midrule
Angle P1 & 18 bins ($10^\circ$ spacing) & \texttt{"The object orientation is about \{0,10,\dots,170\} degrees."} One instance per bin. \\
\midrule
Angle P2 & \begin{tabular}[t]{@{}l@{}}nearly downward; lower right; right-down; right;\\ right-up; upper-right; upward-right; nearly upward\end{tabular} & \texttt{"The object is oriented toward the \{phrase\}."} One instance per phrase. The phrases correspond in order to eight $22.5^\circ$ intervals over $[0^\circ,180^\circ)$. \\
\midrule
Angle P3 & \begin{tabular}[t]{@{}l@{}}diagonally downward; right;\\ upper right; nearly upward\end{tabular} & \texttt{"The object is oriented toward the \{phrase\}."} One instance per phrase. The phrases correspond in order to four $45^\circ$ intervals over $[0^\circ,180^\circ)$. \\
\midrule
\multirow{2}{*}{Angle P4 $(\star)$} & matched (1) & \texttt{"The arrow direction correctly matches the object orientation."} \\
 & mismatched (0) & \texttt{"The arrow direction does not match the object orientation."} \\
\midrule
\multirow{4}{*}{Box P5} & tight & \texttt{"The drawn box tightly and accurately encloses the object."} \\
 & slightly misaligned & \texttt{"The drawn box is slightly misaligned with the object."} \\
 & loose & \texttt{"The drawn box is loose around the object."} \\
 & no match & \texttt{"The drawn box does not match the object at all."} \\
\midrule
\multirow{2}{*}{Box P6 $(\star)$} & tight (1) & \texttt{"The drawn box tightly and accurately encloses the object."} \\
 & not tight (0) & \texttt{"The drawn box does not tightly fit the object."} \\
\bottomrule
\end{tabular}
\end{table*}

\subsection{Stage 1: Adapting CLIP as a Geometry-Aware Verifier}
\label{supp:stage1_impl}

\paragraph{Model and trainable parameters.}
We use pre-trained CLIP ViT-L/14~\cite{radford2021clip} as the base vision--language model and keep both encoders frozen. Only the CoOp~\cite{zhou2022coop} context vectors, the VPT~\cite{jia2022vpt} tokens, and three branch-specific logit scales are trained, which gives 116{,}739 learnable parameters. CoOp uses $m=8$ context vectors of dimension 768, and a separate set is learned for each branch $a\in\mathcal{A}=\{cls,ang,box\}$. VPT uses 4 tokens of dimension 1{,}024 at each of the 24 transformer layers, and these visual tokens are shared by all three branches. For each branch we learn a log-scale parameter $\eta_a$ and compute the branch logits of Eq.~1 as
\begin{equation}
g_{n,c}^{a} = \exp(\eta_a)\,\mathrm{sim}\!\big(\mathbf{e}_n^{I},\mathbf{e}_{c}^{a}\big),
\end{equation}
where $\mathbf{e}_n^{I}=E_I(z_n)$ and $\mathbf{e}_c^{a}=E_T(\mathcal{T}_c^{a})$. Following CLIP, each $\eta_a$ is initialized to $\log(1/0.07)$, which corresponds to a softmax temperature of $0.07$. Because $\eta_a$ is branch-specific and trainable, every branch learns its own confidence calibration.

\paragraph{Training configuration.}
The verifier is trained for 20 epochs with AdamW and batch size 256. The weight decay is $0.01$. CoOp context vectors and the three logit scales use a base learning rate of $5\times10^{-4}$, and VPT tokens use half of that rate. The schedule is cosine annealing with a one-epoch linear warm-up. All learnable vectors are initialized with standard deviation $0.02$.

\paragraph{Context-aware crop and geometric rendering.}
During Stage-1 training, we sample the crop-expansion factor uniformly from $[1.2,1.5]$ and additionally jitter the crop center by up to 5\% of $d_b$. During Stage 2, we use a fixed expansion factor of 1.35 without center jitter to obtain deterministic verifier scores. 
The oriented box contour and the orientation arrow are rendered in magenta with 3\,px thickness. The arrow starts at the box center, has length $0.35\times d_b$, and is aligned with $\theta$.

\paragraph{Angle convention.}
Orientation is defined modulo $180^\circ$, so we represent it by $\theta\in[0^\circ,180^\circ)$. In image coordinates $\theta=0^\circ$ points downward, $\theta=90^\circ$ points to the right, and $\theta$ increases counterclockwise. The two-fold direction ambiguity is resolved by always drawing the arrow toward the half plane selected by this convention, so a given $\theta$ always produces the same rendering. The direction phrases of prompt groups P2 and P3 in Table~\ref{tab:prompt_all_groups} follow the same convention.

\paragraph{Prompt templates.}
Table~\ref{tab:prompt_all_groups} lists the complete literal templates for the prompt groups P1--P6 evaluated in Table~6. All prompts share the same aerial-crop preamble and differ only in the label set that follows it. The class template is identical in every setting, groups P1--P4 vary only the angle label set, and groups P5--P6 vary only the box label set. Main Table~6 therefore varies the decision space while holding the input rendering and the surrounding wording fixed. The rows marked $(\star)$ are the templates used by the final verifier.

\begin{figure*}[!t]
\centering
\includegraphics[width=0.98\textwidth]{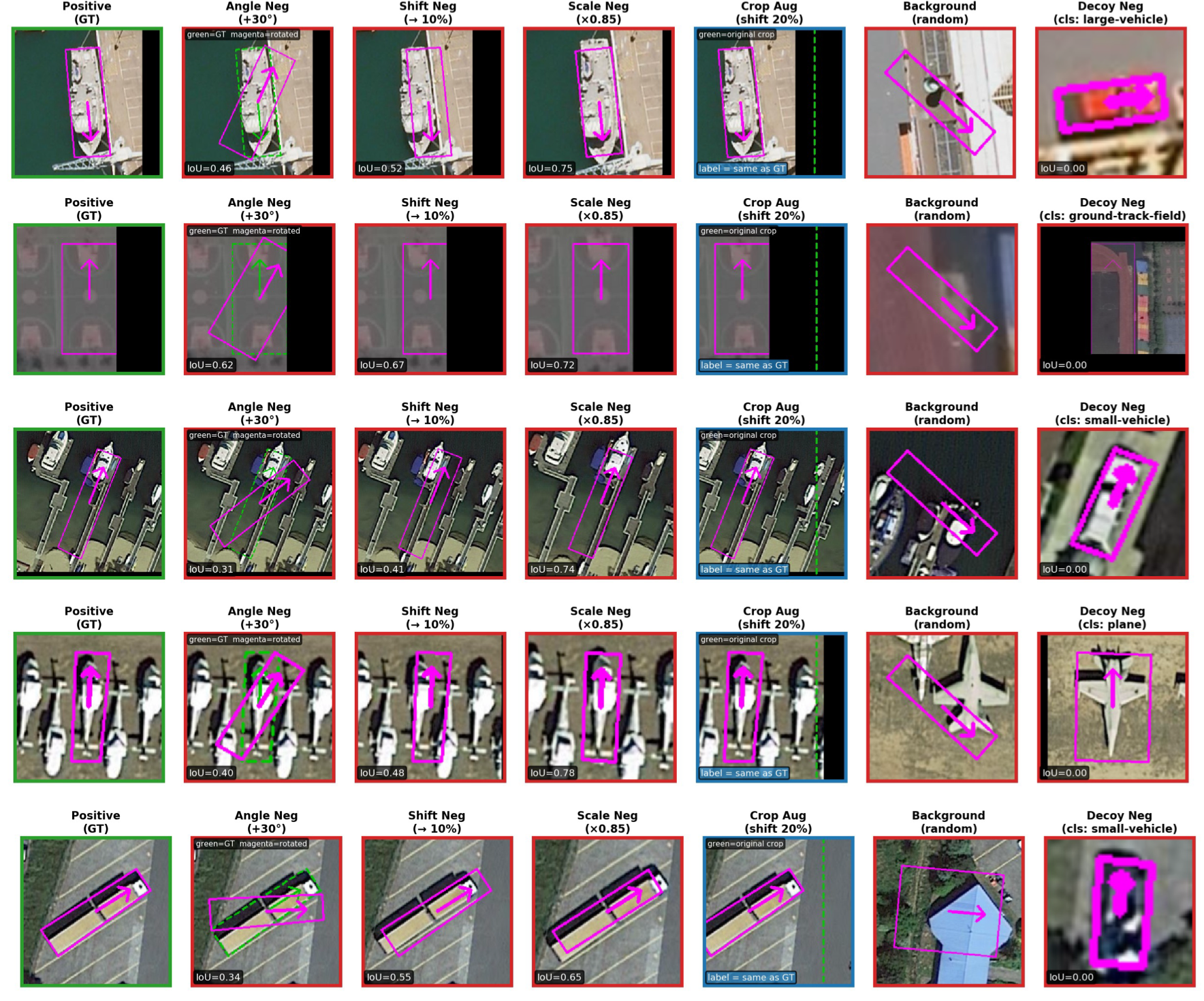}
\caption{Geometry-aware verifier training data. Each row shows a positive crop followed by representative angle, center-shift, scaling, partial-crop, background, and decoy perturbations. IoU is shown where applicable, and box contours and orientation arrows are rendered in magenta.}
\label{fig:negsamples}
\end{figure*}

\paragraph{Negative sample construction.}
For each retained instance we generate one positive crop and 16
instance-conditioned negatives, as illustrated in
Fig.~\ref{fig:negsamples}. The negatives consist of six angle
perturbations, four box-center shifts, three box-scaling perturbations,
two partial-crop shifts, and one decoy object of a different class. A background crop receives the background class and is labeled invalid on both geometric branches, because a box that contains no object has neither a defined orientation nor a tight fit.

\paragraph{Label leakage.}
Both the background crops and the decoy objects are selected using only the retained sparse labels. A background crop is accepted when its rotated IoU with every retained box is below $0.05$. Because unretained instances are invisible at this stage, a small number of background crops may contain an unlabeled object. We keep this behavior deliberately, since removing it would require access to the complete annotations.

\paragraph{Single-class datasets.}
The decoy negative requires at least two categories, so it is omitted on HRSC2016 and each instance there yields one positive and 15 negatives.

\subsection{Stage 2: Verifier-guided Pseudo Supervision}
\label{supp:stage2_impl}

\paragraph{Training phases.}
The full schedule spans 18{,}000 iterations. Iterations 0--2{,}100 form a supervised-only warm-up that uses $\mathcal{L}_{sup}$ alone. The Dense Teacher~\cite{zhou2022denseteacher} loss $\mathcal{L}_{DPL}$ is activated at iteration 2{,}100 and the burn-in stage ends at iteration 6{,}600. The adapted verifier is activated at iteration 6{,}600, and accepted pseudo labels are accumulated in the pseudo-label bank over the remaining iterations. Teacher parameters are updated from the student parameters by EMA following Eq.~14 with momentum $\mu=0.9996$, starting at iteration 1{,}100.

\paragraph{Detector and optimization.}
All detectors are implemented on top of RSST~\cite{li2025llmassisted}, MMDetection~\cite{chen2019mmdetection} and MMRotate~\cite{zhou2022mmrotate}. The primary configuration uses Rotated FCOS~\cite{tian2019fcos} with a ResNet-50~\cite{he2016resnet} backbone and a 5-level FPN. Training runs on four NVIDIA RTX A6000 GPUs with a total batch size of 16. We use SGD with learning rate $0.0025$, momentum $0.9$, and weight decay $10^{-4}$, and we clip gradients at max norm 35. The learning rate is decayed at iterations 12{,}000 and 15{,}000.

\paragraph{Representative selection and verification.}
Teacher proposals are grouped by predicted class and reduced by class-wise rotated NMS with IoU threshold $0.2$. At most 256 representatives are kept per class, ranked by teacher score. No confidence threshold is applied to the teacher output before verification, so the teacher score affects only this ordering and the final acceptance is decided by the verifier score alone. Each representative is rendered as a context-aware crop with the box contour and the orientation arrow, and the verifier produces the class, angle, and box scores that form $q_{ik}$. Unless otherwise noted the fusion exponents are $(\gamma_{cls},\gamma_{ang},\gamma_{box})=(1.2,0.7,0.8)$.

\paragraph{Acceptance and bank.}
A representative is accepted when $q_{ik}\ge\delta$ with $\delta=0.3$. The accepted triples form the set $\mathcal{S}_i^{(t)}$ of Eq.~10 and are merged into the per-image bank $\mathcal{B}_i^{(t)}$ of Eq.~11 from iteration 6{,}600 onward. The merge step compares each newly accepted proposal against the existing same-class entries at rotated IoU $0.6$ and keeps the entry with the higher verifier score. A subsequent deduplication pass is applied over all same-class pairs already in the bank at rotated IoU $0.5$ and again keeps the higher-scored entry. The bank is finally capped at 256 entries per image by verifier score. The sparse ground truth stays exclusively in $\mathcal{L}_{sup}$ and is never inserted into the bank.

\paragraph{Student optimization.}
The time-dependent objective is $\mathcal{L}(t)=\mathcal{L}_{sup}+\lambda_{DPL}(t)\mathcal{L}_{DPL}+\lambda_{pseudo}(t)\mathcal{L}_{pseudo}$. The sparse supervised loss $\mathcal{L}_{sup}$ is computed only on the retained sparse GT and combines Focal Loss~\cite{lin2017focal} with $\gamma=2.0$ and $\alpha=0.25$ for classification, rotated IoU loss for box regression, and binary cross-entropy for centerness. The dense pseudo-label loss $\mathcal{L}_{DPL}$ follows Dense Teacher and combines Quality Focal Loss, Smooth L1, and binary cross-entropy on the dense learning region selected by the Dense Teacher rule with ratio $k=3\%$. The weight $\lambda_{DPL}(t)$ is zero before iteration 2{,}100, ramps linearly from 0 to 1 over iterations 2{,}100--4{,}200, and stays at 1 afterwards. The weight $\lambda_{pseudo}(t)$ is set to 0 before iteration 6{,}600 and switched directly to 1 at that iteration, without a ramp-up. The pseudo-supervised loss uses each stored verifier score directly as an unnormalized per-instance weight, and the weighted losses are averaged over the bank entries of each image.

\paragraph{Remaining training details.}
Two further parts of the training setup are documented separately. Sparse-split
construction, augmentation, mini-batch sampling, and the evaluation protocol are
described in Sec.~\ref{supp:data}. The Stage-1 fine-tuning data size and the
per-ratio verifier accuracy are reported in Sec.~\ref{supp:stage1_robustness}.

\subsection{Sparse Splits and Evaluation Protocol}
\label{supp:data}

\paragraph{Preprocessing.}
For DOTA-v1.0~\cite{xia2018dota} and DOTA-v1.5~\cite{ding2022dota} we
partition the source images into $1{,}024\times1{,}024$ patches with a
200-pixel overlap at a single scale. HRSC2016~\cite{liu2017hrsc2016}
images are used at their original size.

\paragraph{DOTA-v1.5 categories.}
DOTA-v1.5 contains plane (PL), baseball diamond (BD), bridge (BR), ground track field (GTF), small vehicle (SV), large vehicle (LV), ship (SH), tennis court (TC), basketball court (BC), storage tank (ST), soccer-ball field (SBF), roundabout (RA), harbor (HA), swimming pool (SP), helicopter (HC), and container crane (CC). These abbreviations are used in Table~\ref{tab:appendix_perclass_dotav15}.

\paragraph{Sparse label splits.}
For each image, $X\%$ of the ground-truth boxes are retained per category by
instance-level stratified sampling, performed on the original images before patch cropping. For a category with $n$ instances in an image, $\max(1,\lfloor nX/100\rfloor)$ instances are kept, so
any present category keeps at least one instance per original image, although not necessarily per patch. We use
$X\!\in\!\{1,2,5,10\}$ for DOTA-v1.0 and $X\!\in\!\{10,20,30\}$ for both
DOTA-v1.5 and HRSC2016. Because of the minimum-one rule, the realized budgets exceed the nominal ratios. On DOTA-v1.0, the nominal 1/2/5/10\% splits retain 3{,}558/4{,}129/6{,}347/10{,}655 boxes, about 3.6/4.2/6.4/10.8\% of the 98{,}990 ground-truth boxes, and 4{,}860/5{,}096/5{,}779/6{,}516 of the 15{,}749 patches keep at least one annotation. The same fixed random seed (42) is used for every experiment in the main tables, so our method and all
re-trained comparison methods, including RSST~\cite{li2025llmassisted} and
S$^2$Teacher~\cite{lin2026s2teacher}, are trained and evaluated on identical
sparse splits.

\paragraph{Augmentation.}
The teacher receives weak augmentation consisting of random resize with scale ratio $[0.5,1.5]$ together with horizontal, vertical, and diagonal flips, each applied with probability $0.25$.
For the student branch, ColorJitter is wrapped by \texttt{DTRandomApply} with probability $p=0.8$; the brightness, contrast, and saturation factors are sampled from $[0.6,1.4]$, and the hue offset is sampled from $[-0.1,0.1]$. RandomGrayscale is applied with probability $p=0.2$. GaussianBlur is also wrapped by \texttt{DTRandomApply} with its default probability $p=0.5$, using \texttt{PIL.ImageFilter.GaussianBlur} with a radius sampled uniformly from $[0.1,2.0]$.
 We do not use rotation, mosaic, mixup, or cutout.

\paragraph{Multi-source sampling.}
Each mini-batch is drawn by a multi-source sampler that samples the three sources of the sparse dataset in the expected ratio $[2{:}1{:}1]$, in the order \textit{sup}, \textit{unsup\_unlabeled}, and \textit{unsup\_labeled}. The \textit{sup} source contains the patches that retain at least one sparse annotation. It uses only the weak pipeline and produces the terms of $\mathcal{L}_{sup}$. The \textit{unsup\_unlabeled} source contains the patches that retain no annotation, which may still contain unlabeled objects because the sparse split is sampled before patch cropping. It uses the strong and weak two-view pipeline with empty-annotation filtering disabled. The \textit{unsup\_labeled} source revisits exactly the patches of the \textit{sup} source through the same two-view pipeline, so that sparsely labeled patches also contribute teacher--student supervision on their unlabeled regions. The loss $\mathcal{L}_{DPL}$ is the sum of the terms produced by the two unsupervised sources, and $\mathcal{L}_{pseudo}$ is computed from the bank of every image in the batch. This ratio keeps the sparse ground truth from being outweighed by the two consistency streams.

\paragraph{Evaluation.}
Patch-level predictions are merged back to the source images with rotated NMS before evaluation. DOTA performance is reported as oriented mAP$_{50}$ under the standard DOTA protocol. HRSC2016 is reported with both mAP$_{50}$ and COCO-style mAP$_{50:95}$, which separates coarse detection success from localization quality at stricter IoU thresholds.

\paragraph{Rendering limitation.}
Because the crop is square and driven by $d_b=\max(w,h)$, highly elongated objects such as harbors, bridges, and berthed ships occupy a thin band of the $224\times224$ input, and the very small objects introduced in DOTA-v1.5 are strongly upsampled. Both cases reduce the visual evidence available to the geometric branches and are consistent with the failure modes reported in the main text.

\subsection{Stage-1 Fine-tuning Data and Robustness}
\label{supp:stage1_robustness}

Table~\ref{tab:datasize} lists the Stage-1 fine-tuning data size per annotation ratio on DOTA-v1.0. The number of tunable parameters stays at 116{,}739 for every row, because only the CoOp and VPT prompts and the three logit scales are trained. Table~\ref{tab:ratio} reports the per-branch validation accuracy of the adapted verifier at each ratio and shows that every ratio-specific verifier is competent on all three branches even at 1\% supervision.

\begin{table}[!ht]
\centering
\caption{Stage-1 verifier fine-tuning data size per annotation ratio on DOTA-v1.0, counted in rendered crops. The 90/10 train and validation split is drawn from the sparsely annotated training images only, and no evaluation data are used for prompt or hyperparameter selection.}
\label{tab:datasize}
\small
\renewcommand{\arraystretch}{1.1}
\setlength{\tabcolsep}{8pt}
\begin{tabular}{crrr}
\toprule
\textbf{Percent} & \textbf{Train} & \textbf{Val} & \textbf{Total} \\
\midrule
1\%  & 86{,}529  & 9{,}614  & 96{,}143  \\
2\%  & 136{,}078 & 15{,}119 & 151{,}197 \\
5\%  & 200{,}725 & 22{,}302 & 223{,}027 \\
10\% & 327{,}584 & 36{,}398 & 363{,}982 \\
\bottomrule
\end{tabular}
\end{table}

\begin{table}[!ht]
\centering
\caption{Per-branch validation accuracy of the external verifier on DOTA-v1.0 under different annotation ratios.
For each annotation ratio, we report accuracy on the corresponding held-out validation split, with all three branches evaluated on the same samples within that split.
}
\label{tab:ratio}
\small
\renewcommand{\arraystretch}{1.15}
\setlength{\tabcolsep}{6pt}
\begin{tabular}{lccc}
\toprule
\textbf{Label ratio} & \textbf{cls (\%)} & \textbf{ang (\%)} & \textbf{box (\%)} \\
\midrule
1\%  & 97.00 & 87.50 & 88.30 \\
2\%  & 94.56 & 94.74 & 85.13 \\
5\%  & 95.33 & 95.04 & 85.65 \\
10\% & 95.61 & 95.88 & 86.15 \\
\bottomrule
\end{tabular}
\end{table}

\paragraph{Ratio-wise branch behavior.}
Class accuracy stays high across all sparse ratios and ranges from 94.56\% to 97.00\%. Angle accuracy rises from 87.50\% at 1\% labels to 95.88\% at 10\%, while box accuracy stays between 85.13\% and 88.30\%.
Because each ratio is validated on its own subset, these values are not a controlled comparison. They are nonetheless consistent with improved angle prediction at higher annotation ratios, while box accuracy remains comparatively stable. Every reported detector experiment uses the verifier adapted from the corresponding sparse split, and no hidden full-label annotation is used at any point.

\section{Computational Cost}
\label{supp:cost}

Table~\ref{tab:cost_stage1} reports the Stage-1 adaptation cost across annotation ratios. Because only the prompt parameters are trained, Stage-1 adaptation time increases from approximately 3.7h at 1\% labels to 13.9h at 10\%. Table~\ref{tab:cost_stage2} compares the Stage-2 detector-training cost of our method with that of the Dense Teacher baseline at 10\% labels.

External verification requires about $3.5\times$ the wall-clock time and $1.4\times$ the GPU memory, primarily from context-aware crop extraction, geometry rendering, and verifier forward passes. The two per-iteration speeds are not directly comparable over the full schedule, because the verifier is activated only at iteration 6{,}600 of 18{,}000 (Sec.~\ref{supp:stage2_impl}). The first 6{,}600 iterations therefore run at baseline speed and only the remaining 11{,}400 incur the verification overhead, which is why the end-to-end factor is $3.5\times$ rather than the $5.5\times$ ratio of the reported iteration speeds. The verifier is used only during training, so inference speed is identical to the baseline, and the additional training cost is accompanied by a $+6.51$-point mAP$_{50}$ improvement ($61.93\rightarrow68.44$). In GPU-hours, Stage~1 ($\sim$13.9\,h on one GPU) and Stage~2 ($\sim$21.5\,h on four GPUs) total about 99.9 GPU-hours, compared with about 24 GPU-hours for Dense Teacher.
\begin{table}[!ht]
\centering
\caption{Stage-1 verifier adaptation cost on DOTA-v1.0 across annotation ratios, measured on a single RTX A6000.}
\label{tab:cost_stage1}
\small
\renewcommand{\arraystretch}{1.15}
\setlength{\tabcolsep}{8pt}
\begin{tabular}{lcc}
\toprule
\textbf{Labeled ratio} & \textbf{Train / Val} & \textbf{Time} \\
\midrule
1\%  & 86{,}529 / 9{,}614   & $\sim$3.7\,h \\
2\%  & 136{,}078 / 15{,}119 & $\sim$5.8\,h \\
5\%  & 200{,}725 / 22{,}302 & $\sim$8.5\,h \\
10\% & 327{,}584 / 36{,}398 & $\sim$13.9\,h \\
\bottomrule
\end{tabular}
\end{table}

\begin{table}[!ht]
\centering
\caption{Stage-2 end-to-end cost on DOTA-v1.0 at 10\% annotation ($4\times$ RTX A6000), measured against Dense Teacher as the teacher--student baseline. Training time covers the full 18{,}000-iteration schedule, whereas the iteration speed is measured on verifier-active iterations only; the two therefore do not satisfy $\textrm{time}=\textrm{iterations}\times\textrm{speed}$.}
\label{tab:cost_stage2}
\small
\renewcommand{\arraystretch}{1.15}
\setlength{\tabcolsep}{6pt}
\begin{tabular}{lcc}
\toprule
\textbf{Metric} & \textbf{Dense Teacher} & \textbf{\bts{}} \\
\midrule
mAP$_{50}$ (\%) & 61.93         & 68.44 ($+$6.51) \\  
Training time   & $\sim$6\,h    & $\sim$21.5\,h ($3.5\times$) \\
GPU memory      & $\sim$19\,GB/GPU & $\sim$27\,GB/GPU ($1.4\times$) \\
\shortstack[l]{Iter speed\\(verifier-active)} & $\sim$1.0\,s/iter & $\sim$5.5\,s/iter \\
Inference speed & \multicolumn{2}{c}{Same (no overhead)} \\
\bottomrule
\end{tabular}
\end{table}

\section{Additional Ablation Studies}
\label{supp:ablation}

\subsection{Asymmetric Roles of the Verification Branches}
\label{supp:branch_roles}
The three verification branches are useful but not symmetric. Against
the 61.93 mAP$_{50}$ no-verification baseline, class-only and box-only
verification reach 63.39 and 63.49 mAP$_{50}$, and their combination
reaches 68.29 mAP$_{50}$, which accounts for 6.36 of the final
6.51-point gain. The class branch removes semantic false positives and
the box branch suppresses loose or misaligned hypotheses, so these two
aspects provide the broad filtering effect. Every verifier variant
nonetheless improves this no-verification baseline, and the full configuration remains
the best setting at 68.44 mAP$_{50}$, so the gain comes from external
verification itself rather than from any single aspect.

The angle branch contributes along an axis to which mAP$_{50}$ can be relatively insensitive, because moderate orientation errors may still satisfy a rotated-IoU threshold of 0.5, particularly for low-aspect-ratio objects. The
branch is nonetheless substantive for three reasons. Its held-out
accuracy is already 87.5\% at 1\% labels and reaches 95.88\% at 10\%
(Table~\ref{tab:ratio}), and it improves the no-verification baseline by 1.00 point when used alone. Reading a rendered direction cue also requires visual adaptation, since VPT raises angle accuracy from 57.2\% to 90.7\% under identical prompts, and no textual reformulation of the angle label set reaches a comparable accuracy. The best CoOp-only variant attains 71.5\% with the P4 label set, which remains 16.4 points below the 87.9\% that VPT reaches under the same prompts (Table~6, P1--P4). The effect further
surfaces where orientation is actually priced, because our method
retains a 1.9-point mAP$_{50:95}$ advantage over S$^2$Teacher, the strongest competing method at that ratio, while the mAP$_{50}$ margin is only 0.4 points.

The benefit of this branch is nevertheless conditional. The improvement
from 68.29 to 68.44 mAP$_{50}$ is a net figure that already absorbs the
false rejects in Fig.~5(a), where approximately rotationally symmetric
objects have no visually well-defined orientation and multiplicative
fusion can suppress an otherwise valid proposal. We also observe that
class+angle (63.15) does not improve on class alone (63.39). One reading
consistent with Fig.~6 is that the arrow lacks a spatial anchor
until the contour fixes the target extent, which is why the final design
renders the contour and the arrow jointly. Under our single-seed
protocol these margins remain too narrow to establish causality. We
therefore position the verifier as a filter over class and localization
that carries a verified orientation safeguard, and we regard orientation
verification as the aspect with the largest remaining headroom in SAOOD.

Table~\ref{tab:angle_perclass} makes this conditional benefit concrete by comparing class+box and full verification per class on DOTA-v1.0 at 10\% labels. Adding the angle branch helps classes such as baseball diamond ($+3.1$ AP$_{50}$), helicopter ($+1.6$), and soccer-ball field ($+1.5$), and hurts near-symmetric classes such as roundabout ($-2.2$) and storage tank ($-1.1$), for which the angle score can act as noise. The remaining eight classes change by at most 0.4 points. The $+0.15$ mAP$_{50}$ net gain is therefore a selective effect rather than a uniform one.

\begin{table}[!ht]
\centering
\caption{Per-class AP$_{50}$ (\%) of class+box and full verification on DOTA-v1.0 at 10\% labels. The eight classes not listed change by at most 0.4 points.}
\label{tab:angle_perclass}
\small
\renewcommand{\arraystretch}{1.12}
\setlength{\tabcolsep}{6pt}
\begin{tabular}{lccc}
\toprule
\textbf{Class} & \textbf{Class+Box} & \textbf{Full} & \textbf{$\Delta$} \\
\midrule
Baseball diamond & 66.9 & 70.0 & $+3.1$ \\
Helicopter & 79.4 & 81.0 & $+1.6$ \\
Soccer-ball field & 44.1 & 45.6 & $+1.5$ \\
Basketball court & 68.9 & 69.4 & $+0.5$ \\
Ground track field & 64.4 & 63.8 & $-0.6$ \\
Storage tank & 66.2 & 65.1 & $-1.1$ \\
Roundabout & 71.4 & 69.2 & $-2.2$ \\
\bottomrule
\end{tabular}
\end{table}

\subsection{Verifier Score Visualization and Acceptance Behavior}\label{supp:score_visualization}
\begin{figure}[!ht]
\centering
\includegraphics[width=0.92\columnwidth]{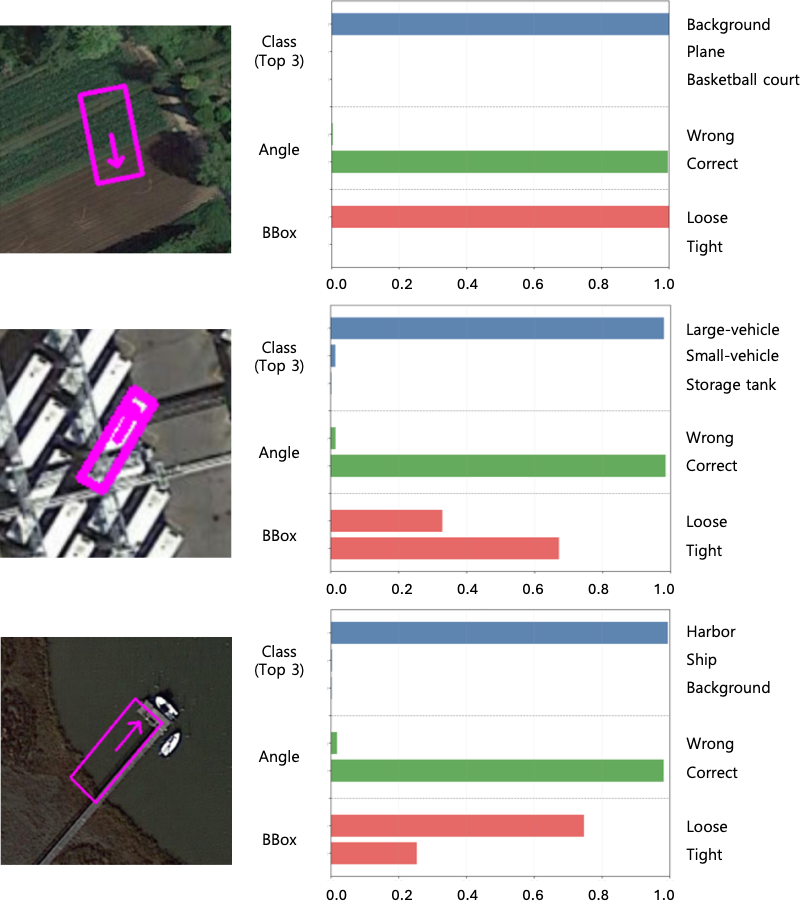}
\caption{Per-branch scores from the adapted verifier for three Stage-2 teacher proposals. Each row: the rendered crop (left) and predicted class/angle/box scores (right). Top: rejected by the class branch (top-1 background). Middle: high across all branches, accepted. Bottom: correct class and angle but loose box, giving a reduced quality score.}
\label{fig:scoreviz}
\end{figure}

Fig.~\ref{fig:scoreviz} visualizes the per-branch scores for three teacher proposals during Stage~2. In the first, the class branch places its top-1 mass on background, so the score read for the teacher-predicted class, $v^{cls}_{ik}$, is close to zero. Because Eq.~9 fuses the three aspects multiplicatively, a near-zero factor on any single aspect drives the fused quality $q_{ik}$ below the acceptance threshold $\delta$ regardless of the values returned by the angle and box branches. A proposal whose crop is judged to contain no object of the predicted class therefore cannot be accepted on the strength of its geometric scores alone. In the second, all three branches agree (correct class, correct orientation, tight box), yielding a high $q$ and acceptance. In the third, class and angle are correct but the box branch favors ``loose'' over ``tight,'' so the multiplicative fusion down-weights the proposal---capturing imprecise localization that detector-internal confidence alone would miss. Rows one and three thus illustrate two distinct outcomes of multiplicative fusion. A near-zero aspect removes the proposal from consideration entirely, whereas a merely reduced aspect only lowers its weight $\tilde q_{im}$ in Eq.~12.

\paragraph{Coverage after external verification.}
The acceptance-threshold ablation in the main text (DOTA-v1.0, 10\% annotations) further clarifies the quality--coverage trade-off. 
Moderate thresholds are effectively equivalent: $\delta=0.3$ and 0.5 obtain 68.44 and 68.31 mAP$_{50}$. Raising the threshold to 0.7, however, reduces performance to 63.33 mAP$_{50}$. After the verifier has removed clear semantic and geometric failures, further increasing purity primarily discards useful pseudo labels. This supports using a moderately permissive threshold so that external verification improves quality without recreating the coverage starvation of strict detector-confidence filtering.

\paragraph{External validity is not confidence recalibration.}
When the training objective and pseudo-label bank are held fixed on DOTA-v1.0 at 1\% annotations, replacing the acceptance signal with teacher-confidence thresholds of 0.3, 0.5, and 0.7 yields 54.47, 53.46, and 54.24 mAP$_{50}$, whereas the CLIP verifier with the same bank reaches 55.77 mAP$_{50}$.  
Removing the bank while keeping verifier-based acceptance lowers this to 55.44 mAP$_{50}$, so verification and bank maintenance contribute jointly rather than interchangeably.
In addition, mixing teacher confidence back into the verifier-weighted pseudo loss lowers performance from 55.77 to 55.23 mAP$_{50}$. These controls show that the external score is not merely a re-scaled detector score: it changes proposal ordering by adding semantic and geometric evidence from a separately adapted representation.

\subsection{Design Sensitivity}\label{supp:design_sensitivity}

\paragraph{Evaluation protocol.}
Fusion and rendering sensitivity are measured on real teacher proposals under a single protocol. Using the DOTA-v1.0 10\% model, we collect the representative proposals that the verifier receives during Stage~2, selected as in Sec.~\ref{supp:stage2_impl} with class-wise rotated NMS at IoU $0.2$, over all 15{,}749 training patches. This gives about 630k proposals, of which about 116k are TPs. A proposal is counted as a TP only when its predicted class matches a GT instance and its rotated IoU is at least 0.5; all remaining proposals are treated as FPs. The complete annotations are used only for this post-hoc analysis. We rank proposals by the fused verifier score $q_{ik}$ and compute TP-vs.-FP ROC-AUC, which measures the verifier's ability to order valid proposals ahead of invalid ones independently of the acceptance threshold. Under this protocol the default verifier reaches 82.2 AUC (Table~\ref{tab:supp_design_sensitivity}).

\paragraph{Fusion exponents.}
We sweep all 216 combinations of $\gamma_{cls}$, $\gamma_{ang}$, and $\gamma_{box}$, with each exponent selected from $\{0.7,0.8,0.9,1.0,1.1,1.2\}$. Every combination is evaluated on the same cached branch scores and TP/FP labels; only the exponents in the multiplicative fusion are changed. AUC ranges from 81.1 to 83.1, a spread of 2.0 points, and the default $(1.2,0.7,0.8)$ attains 82.2.

\paragraph{Rendering-marker styles.}
We evaluate the full factorial set of 27 marker styles: three colors (magenta, green, cyan), three contour widths (2, 3, 5 pixels), and three arrow-length scales ($0.25$, $0.35$, $0.45\times$). The verifier is re-adapted for each style and evaluated on the same proposals. AUC spans 80.1--83.2. The default (magenta, 3 pixels, $0.35\times$) reaches 82.2, the best style (green, 2 pixels, $0.35\times$) reaches 83.2, and the worst (cyan, 5 pixels, $0.35\times$) reaches 80.1. The marginal means vary little: 81.8/81.5/81.1 for 2/3/5-pixel contours, 81.4/81.2/80.8 for magenta/green/cyan, and 81.4/81.2/81.8 for arrow lengths of $0.25/0.35/0.45\times$. Although 2-pixel contours obtain a marginally higher mean AUC, we keep 3 pixels so that the contour and the arrow stay legible for the small, low-resolution instances that dominate aerial imagery.

\begin{table}[!ht]
\centering
\caption{Design sensitivity on real DOTA-v1.0 10\% teacher proposals (TP-vs.-FP ROC-AUC, \%). The default uses $(\gamma_{cls},\gamma_{ang},\gamma_{box})=(1.2,0.7,0.8)$ and the magenta, 3-pixel, $0.35\times$ marker.}
\label{tab:supp_design_sensitivity}
\small
\renewcommand{\arraystretch}{1.12}
\setlength{\tabcolsep}{6pt}
\begin{tabular}{lccc}
\toprule
\textbf{Sweep} & \textbf{Worst} & \textbf{Default} & \textbf{Best} \\
\midrule
Fusion exponents (216) & 81.1 & 82.2 & 83.1 \\
Rendering styles (27) & 80.1 & 82.2 & 83.2 \\
\bottomrule
\end{tabular}
\end{table}

\paragraph{Practical implication.}
Both sweeps change AUC by at most about three points, and the default lies within about one point of the best setting in each. We therefore keep one fusion tuple and one marker style for every benchmark, which avoids introducing per-dataset hyperparameter search into the reported detector comparisons.

\subsection{Cross-dataset Verifier Reuse}
\label{supp:cross_dataset}
The verifier is decoupled from the detector, but its class branch is tied to the class names represented in its class-prompt vocabulary. A DOTA-v1.0 verifier contains prompts for 15 categories and can therefore be reused directly for the 15 categories shared with DOTA-v1.5. It cannot assign a valid class score to DOTA-v1.5's additional container-crane category because that category is absent from the source vocabulary. The DOTA-v1.5 results reported in the paper do not ignore this category: they use a verifier adapted on the DOTA-v1.5 sparse split with a 16-class vocabulary. Prompt coverage is one explicit limitation of direct cross-dataset reuse; dataset shift and annotation conventions may impose additional limitations. To extend a source verifier to a new label set, the missing class prompt and its sparse positive/negative examples must be added and the lightweight CoOp/VPT parameters briefly re-adapted.

\subsection{Non-VLM Verifier Control}
\label{supp:nonvlm}
To test whether the gain requires a vision--language prior or only an additional proposal-quality network, we train an ImageNet-pretrained ResNet-50 verifier on the same rendered crops and sparse annotations, and compare it with the adapted CLIP verifier on the real 10\% teacher proposals of Sec.~\ref{supp:design_sensitivity}. As shown in Table~\ref{tab:nonvlm}, CLIP is higher by 5.8 points in TP/FP AUC and by 18.9 points in angle-branch AUC, and it passes more ground-truth boxes at $\delta=0.3$, while training 0.12M instead of 23.5M parameters. The per-epoch adaptation time is comparable (about 15--17 minutes for both), because crop generation dominates. These results support the adapted CLIP verifier over a generic external quality network, although they do not isolate the contribution of language pre-training.

\begin{table}[!ht]
\centering
\caption{Adapted CLIP verifier versus an ImageNet-pretrained ResNet-50 verifier trained on the same rendered crops (DOTA-v1.0, 10\% labels).}
\label{tab:nonvlm}
\small
\renewcommand{\arraystretch}{1.12}
\setlength{\tabcolsep}{5pt}
\begin{tabular}{lcc}
\toprule
\textbf{Metric} & \textbf{CLIP} & \textbf{ResNet-50} \\
\midrule
TP/FP AUC (\%) & 82.2 & 76.4 \\
Angle-branch AUC (\%) & 82.7 & 63.8 \\
GT-box pass rate at $\delta=0.3$ (\%) & 82.2 & 64.9 \\
Parameters (total / trained) & 428M / 0.12M & 23.5M / 23.5M \\
\bottomrule
\end{tabular}
\end{table}

\section{Additional Result Analysis}
\label{supp:results}

\begin{table*}[!t]
\centering
\caption{Per-class AP comparison on DOTA-v1.5 under the 10\% annotation setting. Class abbreviations are defined in Sec.~\ref{supp:data}. {\color{red}Red} and blue in the $\Delta$ row indicate improvements and declines relative to RSST, respectively. Per-class AP is reported to one decimal, so the mean of a row can differ from the mAP$_{50}$ column by up to 0.03 points. The bottom row reports the number of labeled instances available under the 10\% split, and all compared numbers come from models re-trained in our codebase on identical sparse splits.}

\label{tab:appendix_perclass_dotav15}
\small
\renewcommand{\arraystretch}{1.12}
\setlength{\tabcolsep}{2pt}
\begin{tabular}{l*{16}{c}c}
\toprule
\textbf{Method}
 & \rotatebox{70}{PL}
 & \rotatebox{70}{BD}
 & \rotatebox{70}{BR}
 & \rotatebox{70}{GTF}
 & \rotatebox{70}{SV}
 & \rotatebox{70}{LV}
 & \rotatebox{70}{SH}
 & \rotatebox{70}{TC}
 & \rotatebox{70}{BC}
 & \rotatebox{70}{ST}
 & \rotatebox{70}{SBF}
 & \rotatebox{70}{RA}
 & \rotatebox{70}{HA}
 & \rotatebox{70}{SP}
 & \rotatebox{70}{HC}
 & \rotatebox{70}{CC}
 & \textbf{mAP$_{50}$} \\
\midrule
RSST
 & 76.6 & 61.5 & 37.2 & 65.5 & 41.9 & 58.6 & 75.6 & \textbf{86.0}
 & 45.9 & 57.8 & 35.3 & 68.3 & 47.0 & \textbf{70.8} & 53.3 & 0.0 & 55.10 \\

\textbf{\bts{}}
 & \textbf{80.2} & \textbf{72.1} & \textbf{40.3} & \textbf{73.3} & \textbf{48.5} & \textbf{67.6} & \textbf{76.7} & 85.8
 & \textbf{65.0} & \textbf{61.8} & \textbf{48.5} & \textbf{72.4} & \textbf{57.1} & 66.9 & \textbf{73.2} & \textbf{8.2} & \textbf{62.35} \\
\midrule
$\Delta$
 & {\color{red}+3.6} & {\color{red}+10.6} & {\color{red}+3.1} & {\color{red}+7.8}
 & {\color{red}+6.6} & {\color{red}+9.0} & {\color{red}+1.1} & -0.2
 & {\color{red}+19.1} & {\color{red}+4.0} & {\color{red}+13.2} & {\color{red}+4.1}
 & {\color{red}+10.1} & -3.9 & {\color{red}+19.9} & {\color{red}+8.2} & {\color{red}+7.25} \\
\midrule
\textit{\#Inst.}
 & \textit{3,090} & \textit{539} & \textit{1,845} & \textit{594} & \textit{29,576}
 & \textit{6,407} & \textit{10,062} & \textit{982} & \textit{416} & \textit{1,751}
 & \textit{521} & \textit{800} & \textit{2,678} & \textit{1,141} & \textit{227}
 & \textit{52} & \textit{60,681} \\
\bottomrule
\end{tabular}
\end{table*}

\subsection{Cross-ratio Trends and Scope of Interpretation}\label{supp:cross_ratio}

\paragraph{Cross-ratio summary.}

The patterns discussed below follow directly from the main result tables. On DOTA-v1.0 the margin over the strongest competing method is 0.48, 0.15, 0.51, and 3.20 points at 1\%, 2\%, 5\%, and 10\% labels, whereas on DOTA-v1.5 it decreases from 4.61 to 4.12 and 1.45 points at 10\%, 20\%, and 30\%. The two benchmarks cover different supervision regimes, so read together they describe a single non-monotone trend whose peak lies near the 10\% setting rather than two conflicting trends. HRSC2016 provides a complementary localization-focused comparison because the gain remains larger under COCO-style mAP$_{50:95}$ than under mAP50 at 30\% labels. We use these dataset-specific patterns to discuss the conditions under which external verification may be most useful.

\paragraph{DOTA-v1.0 scaling behavior.}

The main result does not show a constant additive advantage. The margin over the strongest competing method is small at 1--5\% labels and expands at 10\%. From 5\% to 10\% our method gains 4.67 points, while RSST and S$^2$Teacher gain 1.98 and 2.16 points. Together with the valid-pseudo-label accumulation curve in Fig.~2, this pattern is consistent with two bottlenecks. Under extreme sparsity the teacher may fail to propose some missing instances, so no selector can recover them. As the candidate pool improves, proposal validity becomes the larger bottleneck, and an independent verifier can exploit the extra candidates without accepting their errors indiscriminately.

\paragraph{Interpretive scope.}

This is a mechanism-consistent interpretation rather than a direct causal decomposition of proposal recall and selection error, because the reported experiment does not separately intervene on candidate generation while holding the selector fixed. The framework-transfer result nevertheless supports the selection interpretation, since the same verifier improves both one-stage Dense Teacher and two-stage Unbiased Teacher despite their different proposal generators. At 10\% labels the verifier improves the two teacher–student baselines almost identically, by 6.51 and 6.52 points over Dense Teacher and Unbiased Teacher respectively, whereas at 1--5\% labels the gain is consistently larger for Dense Teacher (4.68/5.21/3.65) than for Unbiased Teacher (1.11/1.89/2.62). This ordering is consistent with external quality control being most useful when the candidate pool is dense, although we do not isolate that factor experimentally.

\subsection{Per-class Analysis on DOTA-v1.5 at 10\% Labels}\label{supp:per_class}

\paragraph{Gains under scarce class supervision.}

Table~\ref{tab:appendix_perclass_dotav15} gives the complete 16-class AP$_{50}$ and retained-label breakdown, so the class-frequency analysis can be verified directly without an additional scatter plot. The number of labeled instances available under the 10\% split and the AP$_{50}$ improvement have a moderate negative Spearman association ($\rho=-0.529$, two-sided $p=0.035$, $n=16$); that is, categories with fewer retained labels tend to gain more. The largest per-class gains over RSST occur for helicopter ($+19.9$ AP$_{50}$; 227 labeled instances), basketball court ($+19.1$; 416), soccer-ball field ($+13.2$; 521), and baseball diamond ($+10.6$; 539). Container crane is the most data-scarce category with only 52 retained instances, where RSST obtains 0.0 AP$_{50}$ and our method reaches 8.2 AP$_{50}$. This category remains far from usable accuracy, but the difference indicates that an external prior can still provide a usable signal at a label count where detector-internal confidence has essentially nothing to calibrate on. These observations extend the main-text argument to the class level. The verifier's contribution is largest where class-specific supervision is scarce, even though the overall DOTA-v1.0 margin is largest at 10\% labels, where the candidate pool is richest.

\paragraph{Rarity is not the only explanatory variable.}

Ship has 10,062 retained labels and improves only $+1.1$ AP$_{50}$, whereas harbor gains $+10.1$ with 2,678 labels and large vehicle gains $+9.0$ with 6,407. Both of the latter are categories in which oriented extent is hard to regress and teacher confidence aligns poorly with box validity, so the benefit depends on the type of detector error and not only on label count. Conversely, the two declines occur for tennis court ($-0.2$) and swimming pool ($-3.9$). The tennis-court difference is negligible. Swimming pools have weak or partially occluded boundaries and surrounding regions of similar appearance, and they are also affected by the square-crop rendering limitation of Sec.~\ref{supp:data}, so tight-box verification is less reliable for them. With only 16 category observations, the correlation should be treated as descriptive evidence rather than a causal claim that label count alone determines the gain.

\subsection{Strict-IoU Behavior on HRSC2016}\label{supp:strict_iou}

HRSC2016~\cite{liu2017hrsc2016} provides a complementary test because it contains a single foreground category while requiring precise localization of elongated, strongly oriented ships. 
Measured against the strongest competing method at each ratio, our method improves mAP$_{50}$ by 6.5 points and mAP$_{50:95}$ by 2.1 points at 10\% labels, where that method is RSST. At 30\% labels the mAP$_{50}$ margin contracts to 0.4 points while the mAP$_{50:95}$ margin remains 1.9 points, where it is S$^2$Teacher.
 This separation indicates that the value of verification is not limited to deciding whether a ship is present. Because the dataset has a single foreground class, the class branch reduces to a presence check and the decoy negative is omitted (Sec.~\ref{supp:stage1_impl}), so the geometric branches carry most of the verification signal here. The pattern is therefore consistent with the component ablation, in which the box branch supplies the broad localization gain while the angle branch acts along an axis that mAP$_{50}$ largely does not price, although the present experiment does not isolate the two branches on this dataset.

\subsection{Stability across Sparse Splits}
\label{supp:multiseed}
The main tables use a single sparse split (seed 42). To assess stability, we re-sample the sparse split with three additional seeds (43--45) and re-train RSST and our method on the matched splits at every DOTA-v1.0 ratio. The splits differ substantially: the pairwise overlap of retained ground-truth boxes is 30.6--32.0\% at 1\%, 26.6--27.4\% at 2\%, 19.3--20.6\% at 5\%, and 17.0--17.5\% at 10\%. Table~\ref{tab:multiseed} reports the results. The mean gain over RSST is $+1.04$, $+1.41$, $+0.74$, and $+2.52$ mAP$_{50}$ at 1\%, 2\%, 5\%, and 10\%. Our method is ahead on every split at 1\%, 2\%, and 10\%. At 5\% it trails RSST on one split (seed 43), and the mean gap is smaller than the standard deviation across splits, so the 5\% advantage holds on average rather than on every split. The other compared methods and the ablations are run on seed 42 only.

\begin{table}[!ht]
\centering
\caption{DOTA-v1.0 mAP$_{50}$ (\%) on four independently sampled sparse splits. Seed 42 is the split used in the main text. Std is the sample standard deviation.}
\label{tab:multiseed}
\small
\renewcommand{\arraystretch}{1.1}
\resizebox{\columnwidth}{!}{%
\begin{tabular}{lcccccccc}
\toprule
 & \multicolumn{4}{c}{\textbf{RSST}} & \multicolumn{4}{c}{\textbf{\bts{} (Dense Teacher)}} \\
\cmidrule(lr){2-5}\cmidrule(lr){6-9}
\textbf{Seed} & 1\% & 2\% & 5\% & 10\% & 1\% & 2\% & 5\% & 10\% \\
\midrule
42 & 54.10 & 58.87 & 63.26 & 65.24 & 55.77 & 59.02 & 63.77 & 68.44 \\
43 & 54.20 & 57.79 & 61.91 & 64.52 & 55.71 & 60.36 & 61.63 & 67.65 \\
44 & 55.13 & 58.72 & 62.01 & 65.37 & 55.89 & 59.13 & 62.73 & 67.12 \\
45 & 54.91 & 57.44 & 61.02 & 65.17 & 55.12 & 59.94 & 63.04 & 67.18 \\
\midrule
Mean & 54.59 & 58.21 & 62.05 & 65.08 & 55.62 & 59.61 & 62.79 & 67.60 \\
Std & 0.51 & 0.70 & 0.92 & 0.38 & 0.34 & 0.65 & 0.89 & 0.61 \\
Gain & & & & & $+1.04$ & $+1.41$ & $+0.74$ & $+2.52$ \\
\bottomrule
\end{tabular}%
}
\end{table}

\subsection{Analysis by Object Size and Density}
\label{supp:size_density}
We further group the DOTA-v1.0 objects at 10\% labels by size, using $\sqrt{wh}$ with thresholds of 32 and 96 pixels, and by local density, using the number of other objects within a 100-pixel radius. Table~\ref{tab:size_density} compares RSST and our method in each group. AP$_{50}$ improves in every group. For medium and large objects and for all three density groups, our method adds true positives while removing false positives. For small objects it adds 2{,}332 true positives but also 1{,}018 false positives, so the gain is smaller. In the small and dense intersection it adds 1{,}020 true positives and removes 707 false positives, yet AP$_{50}$ improves by only 0.8 points, which is consistent with the crowded-scene failure mode in Fig.~5(b).

\begin{table}[!ht]
\centering
\caption{AP$_{50}$ (\%) and changes in TP/FP/FN counts from RSST to our method by object size and local density on DOTA-v1.0 at 10\% labels.}
\label{tab:size_density}
\small
\renewcommand{\arraystretch}{1.1}
\resizebox{\columnwidth}{!}{%
\begin{tabular}{lccccc}
\toprule
\textbf{Group} & \textbf{RSST} & \textbf{\bts{}} & \textbf{$\Delta$TP} & \textbf{$\Delta$FP} & \textbf{$\Delta$FN} \\
\midrule
Small ($<$32 px) & 49.3 & 53.1 & $+2{,}332$ & $+1{,}018$ & $-2{,}332$ \\
Medium (32--96 px) & 65.7 & 72.3 & $+1{,}166$ & $-2{,}884$ & $-1{,}166$ \\
Large ($\geq$96 px) & 51.1 & 60.4 & $+845$ & $-2{,}061$ & $-845$ \\
\midrule
Sparse & 57.5 & 64.1 & $+2{,}169$ & $-654$ & $-2{,}169$ \\
Moderate & 57.0 & 63.7 & $+880$ & $-2{,}378$ & $-880$ \\
Dense & 58.1 & 65.7 & $+1{,}294$ & $-895$ & $-1{,}294$ \\
\midrule
Small $\cap$ Dense & 56.6 & 57.4 & $+1{,}020$ & $-707$ & $-1{,}020$ \\
\bottomrule
\end{tabular}%
}
\end{table}

\end{document}